\documentclass{article}
\usepackage{preprint,times}
\usepackage{amsmath,amssymb}
\usepackage{booktabs,graphicx,multirow,tabularx}
\usepackage{xcolor,tikz,pgfplots}
\pgfplotsset{compat=1.18}
\usetikzlibrary{arrows.meta,positioning,calc}
\usepackage{placeins}
\usepackage{capt-of}
\PassOptionsToPackage{hyphens}{url}
\usepackage{hyperref}
\usepackage{url}
\hypersetup{hidelinks,pdfauthor={}}
\definecolor{projecturl}{HTML}{1B4B8A}

\makeatletter
\renewcommand{\section}{\@startsection{section}{1}{\z@}
  {-1.4ex plus -.3ex minus -.2ex}{.7ex plus .2ex}
  {\large\sc\raggedright}}
\renewcommand{\subsection}{\@startsection{subsection}{2}{\z@}
  {-1.2ex plus -.3ex minus -.2ex}{.4ex plus .1ex}
  {\normalsize\sc\raggedright}}
\renewcommand{\subsubsection}{\@startsection{subsubsection}{3}{\z@}
  {-1.0ex plus -.2ex minus -.1ex}{.3ex plus .1ex}
  {\normalsize\sc\raggedright}}
\makeatother

\ifdefined\pdfinfoomitdate\pdfinfoomitdate=1\fi
\ifdefined\pdfsuppressptexinfo\pdfsuppressptexinfo=-1\fi
\title{When Do Two Hops Suffice?\\Learning Reusable Composition in Looped Transformers}
\author{%
  {\bfseries Ru Wang\thanks{Correspondence: \href{mailto:ru.wang@weblab.t.u-tokyo.ac.jp}{ru.wang@weblab.t.u-tokyo.ac.jp}}\hspace{1.65em}Gouki Minegishi\hspace{1.5em}Yivan Zhang\hspace{1.5em}Qi Cao\hspace{1.5em}Yutaka Matsuo}\\[5pt]
  The University of Tokyo\\[4.5pt]
  {\small{\color{black!70}\textsc{Project page:}}\;\href{https://physicsru.github.io/two-hops-suffice/}{\color{projecturl}https://physicsru.github.io/two-hops-suffice/}}%
}
\begin{document}
\maketitle
\begin{abstract}
Systematic reasoning requires chaining learned atomic operations far beyond the depths seen in training, where supervising every long horizon is combinatorially intractable. Weight-shared looped Transformers offer a natural substrate by applying one shared block per step, yet under shallow ($\le 2$-hop) supervision they collapse immediately past the training horizon. Through causal interventions, we trace this collapse to a representation-interface failure rather than missing atomic competence: \emph{semantic decodability does not guarantee continuous composability}. Even when single-step states decode to the right tokens, hidden representations drift across loops, corrupting not only newly written outputs but, crucially, unexecuted operations that must wait through preceding loops before their inputs arrive. Without routing gates, test-time discretization, or deeper labels, we train a standard full-causal looped Transformer from $\le 2$-hop answers by pairing shallow execution alignment with \emph{Waiting-State Consistency (Wait-CS)}, a label-free self-supervised objective on clean or noise-perturbed synthetic states that preserves and locally contracts waiting operations around an unconstrained execution frontier. Trained on $\le 2$-hop answers alone, the model extrapolates $1{,}024\times$ beyond its training depth ($99.92\%$ accuracy at $2{,}048$ hops, where chain-of-thought, deeper supervision, reinforcement learning, and prior recurrent objectives hit sharp depth walls) and transfers the same shallow recipe to non-bijective navigation and dynamic in-context lookup. Read-tolerance probes further reveal that generalizing and failing loops share essentially the same single-step read tolerance: deep composition turns on once waiting drift and write error fall below this threshold ($\rho < 1$) and saturates inside a locally contractive basin, while its delayed emergence during training reflects earlier stabilization of waiting operations followed by slower refinement of continuous entity writes. Two hops thus suffice once a looped network learns to keep both waiting operations and written outputs readable across loops.

\end{abstract}
\section{Introduction}
\label{sec:introduction}

Compositional generalization makes learning reusable: a learner acquires atomic skills once and applies them in combinations it has never encountered. Learning each combination separately becomes impractical as the number of operations and their composition depth grow. People instead transfer newly learned operations to novel inputs and compositions, motivating a longstanding goal of systematic generalization \citep{fodor1988connectionism,lake2017building,lake2019human}.

Neural models have made progress toward this goal, but reliable reuse remains a central difficulty. Meta-learning can induce human-like systematicity \citep{lake2023humanlike}, while controlled implicit multi-hop tasks can require rapidly increasing training data \citep{yao2025implicit}. Recurrent-depth Transformers improve composition, but recent experiments on compositional generalization to longer chains progressively add deeper answer supervision \citep{kohli2026loop}. Circuit-specific Transformers provide shallow-to-deep solutions with structured routing \citep{ito2026circuits}. These results motivate a more specific question: \emph{how can a full-causal looped Transformer learn reusable execution from answers that require at most two atomic operations?}

Our starting point is that reuse requires more than a correct local answer. A relation may be forgotten before its input arrives, or its result may be altered before the next operation consumes it. We express the desired computation through three state roles: \emph{wait}, \emph{execute}, and \emph{hold}. Waiting positions preserve the relation needed for a future step, and completed positions retain the entity computed at an earlier step. We use these roles to define training objectives and to examine learned execution.

Prior analyses of multi-step failures focus on horizon-dependent chain-of-thought error accumulation beyond independent per-step rates \citep{motwani2025h1}, fixed-depth capacity limits without weight sharing \citep{ye2026connectivity}, or realigning newly written two-hop bridge states \citep{fu2026discoloop}. Yet in a shared-weight loop with one loop per hop, even models that execute single-step transitions reliably from clean states collapse to chance on deeper chains. Moreover, realigning written outputs after every loop still fails to sustain deep execution: before a later operation is ever invoked, its \emph{waiting} representation silently drifts across preceding loops until the shared update can no longer read it.

\begin{figure}[!t]
\centering
\includegraphics[width=\linewidth]{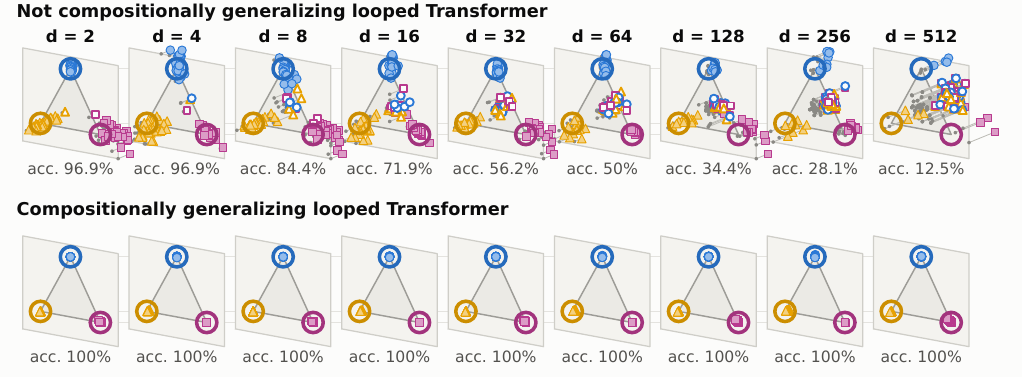}
\caption{\textbf{Interpretability probe of internal state geometry under Wait-CS before and after compositional generalization emerges.} Probing the same $\le 2$-hop trained Clean Wait-CS looped Transformer at 60k updates (top, shallow answers largely learned but before delayed generalization) and 200k updates (bottom, after compositional generalization) across 32 three-cycle chains ($R=d$ recurrent loops, one per hop). Rings mark each cycle's three target entity embeddings, and colored markers show the last three hidden states (filled/hollow: correct/incorrect nearest-embedding decoding; off-plane residual compressed $\sim\!10\times$; printed numbers report LM-head answer accuracy). Before generalization turns on, states drift progressively off the entity manifold with depth ($96.9\%$ at $d=2 \to 12.5\%$ at $d=512$); after generalization emerges, states stay confined near their target embeddings ($100\%$ through $d=512$; Section~\ref{sec:main-mechanism}; Appendix~\ref{app:depth-state-geometry}).}
\label{fig:depth-state-geometry}
\end{figure}

We prevent this drift without deeper execution traces: answer labels stop at depth two. Anchors reuse them as embedding targets, encouraging written outputs to match subsequent operations' input interface, while random entity prefixes provide positional coverage. Constructed-state consistency (CS) trains preservation on random synthetic states representing deeper compositions, instantiated on unexecuted positions from clean inputs (\emph{Clean Wait-CS}) or Gaussian-perturbed inputs (\emph{Denoising Wait-CS}), while inference retains full-causal attention and continuous states. In a world with $N_E$ entities and $N_R$ atomic relations, the answer-label inventory is $N_E N_R(1+k)$ for $k$ trained successors per relation: linear in $N_R$ at fixed $N_E,k$, while test programs grow as $N_R^d$.

Training with Wait-CS enables this $\le 2$-hop supervised loop to generalize across hundreds of hops, and interpretability probing of the trained Wait-CS trajectory reveals what changes geometrically inside the loop when generalization emerges (Figure~\ref{fig:depth-state-geometry}). At 60k updates, once shallow answers are largely learned but before deep generalization turns on, hidden states drift progressively off the target entity manifold as loop depth grows ($96.9\%$ at $d=2 \to 12.5\%$ at $d=512$); by 200k updates in the same run, states remain confined near their target entity embeddings across all tested depths ($100\%$ through $d=512$). Tracing what drives this geometric transition across training motivates our read-tolerance analysis in Section~\ref{sec:main-mechanism}.

Our contributions are:
\begin{itemize}
\setlength{\itemsep}{3pt plus 2pt minus 1pt}
\setlength{\parskip}{0pt}
\item \textbf{Self-supervised state preservation.} Constructed-state consistency trains a shared loop around an unconstrained execution frontier without deeper labels; role ablations isolate waiting-state preservation (\emph{Clean Wait-CS}) as the simplest sufficient CS role, while \emph{Denoising Wait-CS} exhibits local contraction in a waiting-state perturbation probe (Sections~\ref{sec:method}, \ref{sec:main-wait}, \ref{sec:main-mechanism}).
\item \textbf{Deep and cross-problem composition from $\le 2$-hop answers.} A full-causal loop reaches 100.00\% accuracy through $d=1024$ and 99.92\% at $d=2048$ with Denoising Wait-CS (99\% Clean; Figure~\ref{fig:frontier-models}), whereas chain-of-thought, deeper CE, RL, and ported loop losses hit sharp depth walls (Table~\ref{tab:main-depth}); it also reaches 100.00\% on non-bijective 2D grid navigation and 98.53\%--99.37\% mean accuracy at $d=128$ on dynamic in-context tables (Table~\ref{tab:cross-problem}).
\item \textbf{Mechanistic boundary of multi-loop reuse.} State interventions separate written-output misalignment from multi-loop waiting drift, showing that crossing below next-loop read tolerance ($\rho_{\mathrm{wait}}, \rho_{\mathrm{write}} < 1$) triggers the onset of deep generalization while wider margins sustain full accuracy and denoising contraction restores perturbed waiting states (Section~\ref{sec:main-mechanism}; Figure~\ref{fig:depth-state-geometry}, Figures~\ref{fig:interface-repair}--\ref{fig:read-tolerance-gate}).
\end{itemize}

\section[Setting]{Setting\label{sec:setting}}
\subsection[Compositional generalization as reuse of atomic operations]{Compositional generalization as reuse of atomic operations\label{sec:task}\label{sec:compositional-generalization}}

Compositional generalization is the ability to evaluate new compositions of known atomic operations whose query--answer pairs were absent from training. We test new combinations and longer compositions of these operations; the focus is compositional generalization, rather than an isolated test of length generalization.

\begin{figure}[!t]
\centering
\includegraphics[width=\linewidth]{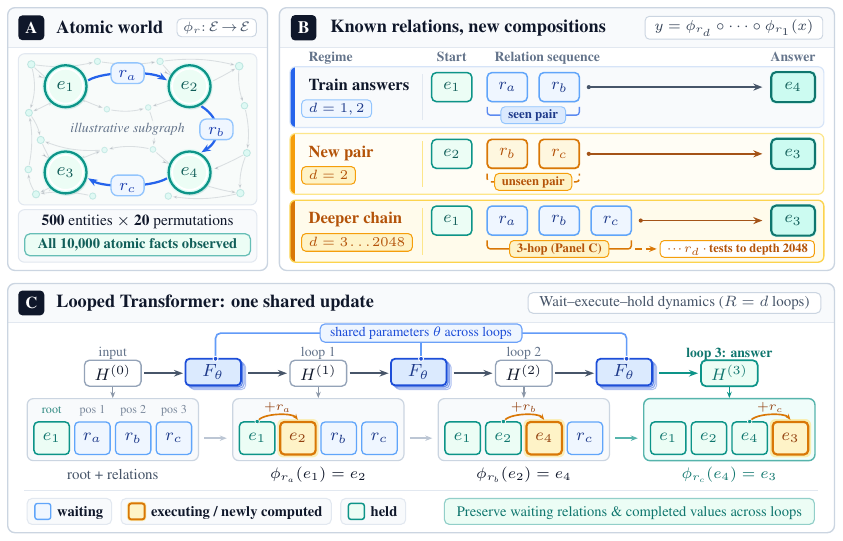}
\caption{\textbf{Known skills, new compositions.} Atomic relations define a fixed world (A); tests recombine them and increase the number of successive applications (B). A shared Transformer can reuse the same wait--execute--hold update across loops (C). Intermediate entities are computed at inference.}
\label{fig:task-overview}
\end{figure}

Let $\mathcal E$ be an entity set and each relation $r\in\mathcal R$ define an atomic map $\phi_r:\mathcal E\to\mathcal E$. A query $(x,r_1,\ldots,r_d)$ requires
\begin{equation}
 v_0=x,\qquad v_i=\phi_{r_i}(v_{i-1}),\qquad y=v_d.
 \label{eq:task-composition}
\end{equation}
The controlled world contains $N_E=500$ entities and $N_R=20$ random permutation maps. Training reveals all atomic facts and two-hop answers for $k=8$ successors per relation: 10,000 atomic and 80,000 composed labels. Of the 400 ordered relation pairs, 160 are used for training, 20 for validation, and 220 for testing. Atomic knowledge is therefore fixed and fully observed; evaluation changes how it is composed (Figure~\ref{fig:task-overview}).

Positional coverage is deliberate: random prefixes extend shallow inputs to 131 tokens, covering depth-128 queries (129 tokens). Evaluation extends compositional execution to depths 1024 and 2048 while answer labels remain at depth $\leq2$.

Evaluation tests training-only adjacencies (\texttt{all\_seen}), chains with one held-out adjacency (\texttt{one\_new}), and uniformly sampled chains excluding validation adjacencies (\texttt{random}) under looped inference $R=d$ (per-benchmark splits in Appendix~\ref{app:data-protocol}).

\subsection{Frontier model accuracy declines on long chains}
\label{sec:frontier-models}

\begin{figure}[!t]
\centering
\includegraphics[width=\linewidth]{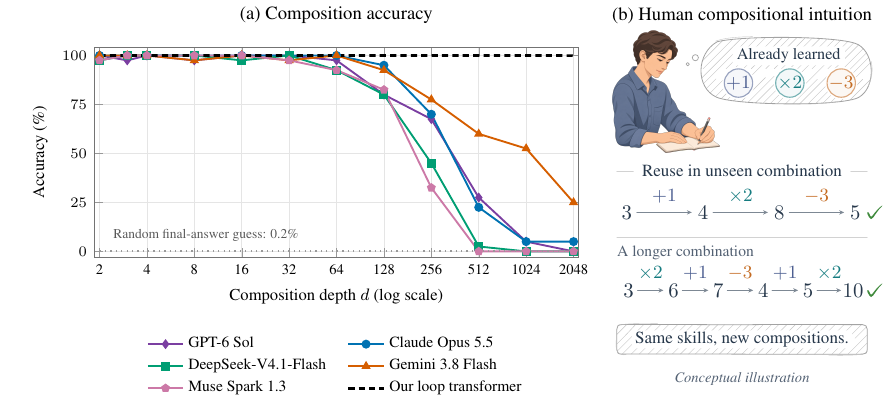}
\caption{\textbf{API evaluation and the compositional ideal.} Left: five APIs and our Denoising Wait-CS loop evaluated through depth 2048 (protocols in Appendix~\ref{app:api-protocol}). Accuracy scores the final entity; uniform guessing gives $1/500=0.2\%$ at every depth, and safety refusals (affecting only Claude Opus 5.5) count as failures. Right: human skill reuse as an error-free conceptual ideal, not measured performance.}
\label{fig:frontier-models}
\end{figure}

We also give API models the complete atomic fact table in context, where end-to-end accuracy declines sharply on long chains (Figure~\ref{fig:frontier-models}). At depth 2048, Gemini 3.8 Flash~\citep{google2026gemini38flash} scores 25\%, Claude Opus 5.5~\citep{anthropic2026opus55} scores 5\% (entirely due to safety refusals; every non-refused answer is correct), and GPT-6 Sol~\citep{openai2026gpt6}, DeepSeek-V4.1-Flash~\citep{deepseekai2026deepseekv41flash}, and Muse Spark 1.3~\citep{meta2026musespark13} score 0\%. By contrast, our looped Transformer with Denoising Wait-CS, trained only on $\le 2$-hop answers, sustains 99.92\% mean accuracy at depth 2048 (Section~\ref{sec:experiments}). Because API models retrieve facts in context under unequal compute budgets rather than training on the fixed world, this evaluation provides practical reliability context rather than a compute- or protocol-matched comparison (Appendix~\ref{app:api-protocol}).

\section[Method]{Method\label{sec:method}}

\subsection{A shared loop as a reusable atomic computation}

Human compositional learning motivates acquiring operations that can be invoked in new combinations \citep{lake2017building,lake2019human}. A looped Transformer offers a natural implementation: it repeatedly applies the same parameterized transformation \citep{dehghani2019universal,kohli2026loop},
\begin{equation}
 H^0=\operatorname{Embed}(x,r_1,\ldots,r_d),\qquad H^{t+1}=F_\theta(H^t).
 \label{eq:loop-model}
\end{equation}
One loop can therefore reuse a learned atomic operation at the next position. Weight sharing makes this possible but does not enforce it: the model must preserve an operation before execution and its result afterward. We train this preservation behavior explicitly.

\subsection{Waiting, execution, and holding}
\label{sec:construction}

We distinguish three roles for a relation position: \emph{wait} while its predecessor value is unavailable, \emph{execute} its atomic relation when that value arrives, and \emph{hold} the resulting entity for later positions. These roles describe the desired behavior of continuous hidden states; they are not extra vocabulary tokens. The training objectives below encourage waiting relations and computed values to remain usable across loops. Role ablations, operand interventions, drift probes, and extended rollouts test the resulting learned behavior. Building predecessor-only routing and soft entity re-embedding directly into the architecture already solves the tested depths from shallow answers (Appendix~\ref{app:reembed-details}); our focus below is learning reusable execution in a standard full-causal loop: four shared causal Transformer blocks applied for $R=d$ loops without specialized routing (Appendix~\ref{app:standard-loop-details}).

\subsection{Learning state preservation}
\label{sec:objectives}

Can a standard full-causal loop learn related dynamics without enforcing that interface? Just looping with shallow answer cross-entropy (CE) stays near chance beyond two hops. The tested deeper CE and reward-training recipes also retain a depth boundary (Table~\ref{tab:main-depth}). We therefore add direct training objectives for state preservation.

\begin{figure}[!t]
\centering
\includegraphics[width=0.96\linewidth]{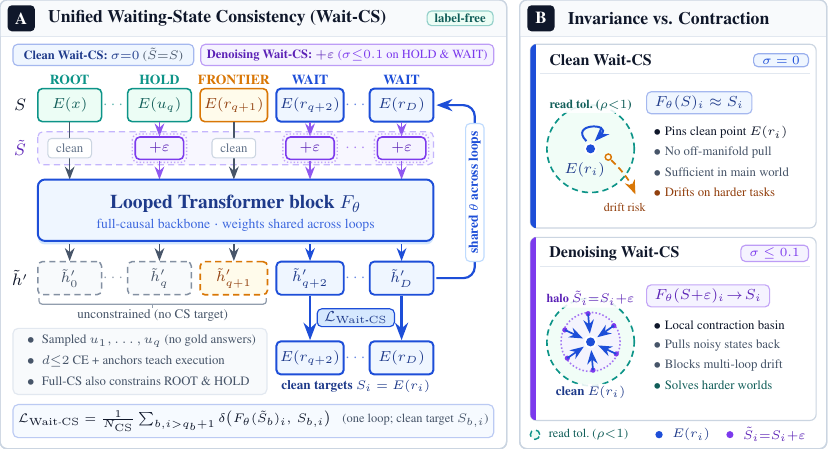}
\caption{\textbf{Self-supervised constructed-state consistency (CS).} \textbf{A:} Unified \emph{Wait-CS} under Clean ($\sigma=0$, $\tilde S=S$) and Denoising ($\sigma\le 0.1$, Gaussian noise $+\varepsilon$ on \textsc{hold} and \textsc{wait} states) regimes. With token embedding map $E$, synthetic waiting positions serve as their own clean targets $S_i=E(r_i)$ ($i>q+1$), leaving \textsc{root}, \textsc{hold}, and the executing \textsc{frontier} unconstrained (Full-CS additionally constrains \textsc{root} and \textsc{hold}). \textbf{B:} At the objective level around $E(r_i)$ (within the read-tolerance ring $\rho<1$; Section~\ref{sec:main-mechanism}), Clean Wait-CS penalizes only clean-point drift ($F_\theta(S)_i\approx S_i$), whereas Denoising Wait-CS explicitly trains local contraction ($F_\theta(S+\varepsilon)_i\to S_i$).}
\label{fig:execution-states}
\end{figure}

For a synthetic chain of constructed depth $D$, construct a detached state $S$ with a root entity, independently sampled entity embeddings at completed positions, and relation embeddings at the remaining positions (Figure~\ref{fig:execution-states}).
The sampled entities are independent of the chain's correct prefix values.
The executing frontier receives no CS target.
Given an input $\tilde S_b$ formed from $S_b$ under noise scale $\sigma \ge 0$, using a role mask $M_{b,i}$ and the same normalization $N_{\mathrm{CS}}$ across role ablations, minimize
\begin{equation}
 \mathcal L_{\mathrm{CS}}=\frac{1}{N_{\mathrm{CS}}}\sum_{b,i\ne q_b+1}M_{b,i}
 \delta\!\left(F_\theta(\tilde S_b)_i,S_{b,i}\right).
 \label{eq:cs}
\end{equation}
Here $b$ indexes synthetic chains, $q_b$ is the number of completed positions in chain $b$, and $q_b+1$ is its frontier.
$\delta$ is normalized squared displacement (Appendix~\ref{app:cs-details}), and $N_{\mathrm{CS}}$ counts all nonfrontier positions in the batch.
Full-CS selects all nonfrontier roles; Wait-CS selects positions after it ($i > q_b+1$).
CS requires no answer labels: its preservation targets are copied from the synthetic input states, without relation-table lookups or computed intermediate values. We instantiate waiting-state consistency (\emph{Wait-CS}) in two regimes: \textbf{Clean Wait-CS} ($\sigma=0, D=32$), where $\tilde S_b = S_b$ tests minimal clean-state preservation, and \textbf{Denoising Wait-CS} ($\sigma\le 0.1, D=128$), which adds row-level Gaussian noise with relative scale drawn uniformly from $[0, 0.1]$ to constructed waiting and completed states on longer synthetic chains while training waiting positions ($i > q_b+1$) to return to their clean input embeddings $S_{b,i}$; all runs share identical 0--128 shallow prefix coverage and maximum training sequence length (implementation details in Appendix~\ref{app:cs-details}; factorial ablation of $D$ and $\sigma$ in Appendix~\ref{app:ext-problems}).

\paragraph{Where the training targets come from.}
The training objective is $\mathcal L_{\mathrm{CE}}+\beta_A\mathcal L_{\mathrm{anchor}}+\beta_C\mathcal L_{\mathrm{CS}}$. Answer CE uses labels of depth at most two, and anchors reuse $v_1,v_2$ as targets from the model's own detached embeddings: for relation $i$ after the root, the target is its input embedding before loop $i$ and its known entity embedding from that loop onward, providing soft state and timing constraints without extra answer labels or forward-state replacements. To supply unlabeled positional coverage (Section~\ref{sec:task}), we prepend 0--128 random entity tokens to shallow queries without changing their answers; root and prefix self-copy targets belong to $\mathcal L_{\mathrm{anchor}}$ across all ablations (Appendix~\ref{app:method-details}).

\begin{table}[!t]
\centering
\begingroup
\fontsize{8}{9.1}\selectfont
\setlength{\tabcolsep}{1pt}
\setlength{\parindent}{0pt}
\renewcommand{\arraystretch}{1.03}
\newcommand{\depthv}[2]{#1&{\fontsize{6}{7}\selectfont\color{black!55}(#2)}}%
\newcommand{\deptha}[1]{#1&}%
\newcommand{\depthbest}[1]{\phantom{#1}\llap{\textbf{#1}}}%
\newcommand{\depthna}{\multicolumn{1}{c}{---}&}%
\newcommand{\depthhd}[1]{\multicolumn{1}{c}{#1}&}%
\newcommand{\depthgrp}[1]{\multicolumn{11}{@{}l}{\textit{#1}}\\[-1pt]}
\begin{tabular*}{\linewidth}{@{\extracolsep{\fill}}l*{4}{r@{\extracolsep{0pt}\,}r@{\extracolsep{\fill}\hspace{4pt}}}r@{\extracolsep{0pt}\,}r@{}}
\toprule
\textbf{(a)} & \multicolumn{10}{c}{Composition depth $d$}\\
\cmidrule(l){2-11}
Model / training & \depthhd{2} & \depthhd{3} & \depthhd{4} & \depthhd{8} & \depthhd{16}\\
\midrule
\depthgrp{API models: atomic facts in context}
GPT-6 Sol~\citep{openai2026gpt6} & \deptha{\depthbest{100.00}} & \deptha{97.50} & \deptha{\depthbest{100.00}} & \deptha{97.50} & \deptha{\depthbest{100.00}} \\
Claude Opus 5.5~\citep{anthropic2026opus55} & \deptha{\depthbest{100.00}} & \deptha{\depthbest{100.00}} & \deptha{\depthbest{100.00}} & \deptha{\depthbest{100.00}} & \deptha{\depthbest{100.00}} \\
Gemini 3.8 Flash~\citep{google2026gemini38flash} & \deptha{\depthbest{100.00}} & \deptha{\depthbest{100.00}} & \deptha{\depthbest{100.00}} & \deptha{97.50} & \deptha{\depthbest{100.00}} \\
DeepSeek-V4.1-Flash~\citep{deepseekai2026deepseekv41flash} & \deptha{97.50} & \deptha{\depthbest{100.00}} & \deptha{\depthbest{100.00}} & \deptha{\depthbest{100.00}} & \deptha{97.50} \\
Muse Spark 1.3~\citep{meta2026musespark13} & \deptha{97.50} & \deptha{\depthbest{100.00}} & \deptha{\depthbest{100.00}} & \deptha{\depthbest{100.00}} & \deptha{\depthbest{100.00}} \\
\midrule
\depthgrp{Trained models:}
Vanilla-4 (non-looped) + CE & \depthv{99.91}{$<$0.01} & \depthv{0.30}{0.01} & \depthv{0.20}{0.01} & \depthv{0.20}{$<$0.01} & \depthv{0.22}{$<$0.01} \\
Chain-of-thought ($\le 2$-hop traces) & \depthv{\depthbest{100.00}}{0.00} & \depthv{0.00}{0.00} & \depthv{0.00}{0.00} & \depthv{0.00}{0.00} & \depthv{0.00}{0.00} \\
Loop + CE & \depthv{\depthbest{100.00}}{0.00} & \depthv{0.20}{0.00} & \depthv{0.17}{0.01} & \depthv{0.17}{$<$0.01} & \depthv{0.12}{0.00} \\
Loop + CE + anchor + prefix & \depthv{\depthbest{100.00}}{0.00} & \depthv{\depthbest{100.00}}{0.00} & \depthv{\depthbest{100.00}}{0.00} & \depthv{78.35}{1185.72} & \depthv{53.54}{2386.14} \\
Loop + CE ($d\!\leq\!32$) & \depthv{\depthbest{100.00}}{0.00} & \depthv{99.99}{$<$0.01} & \depthv{99.95}{$<$0.01} & \depthv{99.88}{$<$0.01} & \depthv{99.92}{$<$0.01} \\
Loop + CE/RL ($d\!\leq\!8$) & \depthv{90.13}{0.04} & \depthv{92.30}{3.55} & \depthv{93.84}{4.23} & \depthv{96.00}{6.64} & \depthv{85.78}{123.87} \\
Loop + SFT$\to$RL ($d\!\leq\!8$) & \depthv{89.89}{0.05} & \depthv{91.99}{2.87} & \depthv{94.03}{1.32} & \depthv{96.66}{0.66} & \depthv{84.28}{59.19} \\
\midrule
\depthgrp{Published loop objectives (ported to $\le 2$-hop supervision)}
Recall + prog.\ loss~\citep{bansal2022overthinking} & \depthv{77.32}{4.39} & \depthv{0.26}{$<$0.01} & \depthv{0.14}{$<$0.01} & \depthv{0.27}{$<$0.01} & \depthv{0.16}{0.01} \\
NDR~\citep{csordas2022ndr} & \depthv{84.91}{0.73} & \depthv{16.15}{54.61} & \depthv{1.66}{2.62} & \depthv{0.21}{$<$0.01} & \depthv{0.23}{0.01} \\
Input injection~\citep{fan2025looped} & \depthv{85.89}{18.35} & \depthv{0.76}{0.67} & \depthv{0.17}{$<$0.01} & \depthv{0.32}{$<$0.01} & \depthv{0.23}{$<$0.01} \\
Dynamic recurrence~\citep{kohli2026loop} & \depthv{81.43}{24.84} & \depthv{0.21}{$<$0.01} & \depthv{0.19}{$<$0.01} & \depthv{0.25}{0.01} & \depthv{0.19}{0.01} \\
FPR mixing~\citep{movahedi2026fixedpoint} & \depthv{89.92}{0.33} & \depthv{76.65}{1.90} & \depthv{62.35}{2.57} & \depthv{31.43}{56.67} & \depthv{8.79}{30.35} \\
\midrule
Loop + Clean Wait-CS (ours) & \depthv{\depthbest{100.00}}{0.00} & \depthv{\depthbest{100.00}}{0.00} & \depthv{\depthbest{100.00}}{0.00} & \depthv{\depthbest{100.00}}{$<$0.01} & \depthv{\depthbest{100.00}}{0.00} \\
\textbf{Loop + Denoising Wait-CS (ours)} & \depthv{\depthbest{100.00}}{0.00} & \depthv{\depthbest{100.00}}{0.00} & \depthv{\depthbest{100.00}}{0.00} & \depthv{\depthbest{100.00}}{0.00} & \depthv{\depthbest{100.00}}{0.00} \\
\bottomrule
\addlinespace[2pt]
\toprule
\textbf{(b)} & \multicolumn{10}{c}{Composition depth $d$}\\
\cmidrule(l){2-11}
Model / training & \depthhd{32} & \depthhd{64} & \depthhd{128} & \depthhd{256} & \depthhd{512}\\
\midrule
\depthgrp{API models: atomic facts in context}
GPT-6 Sol & \deptha{\depthbest{100.00}} & \deptha{97.50} & \deptha{80.00} & \deptha{67.50} & \deptha{27.50} \\
Claude Opus 5.5 & \deptha{\depthbest{100.00}} & \deptha{\depthbest{100.00}} & \deptha{95.00} & \deptha{70.00} & \deptha{22.50} \\
Gemini 3.8 Flash & \deptha{97.50} & \deptha{\depthbest{100.00}} & \deptha{92.50} & \deptha{77.50} & \deptha{60.00} \\
DeepSeek-V4.1-Flash & \deptha{\depthbest{100.00}} & \deptha{92.50} & \deptha{80.00} & \deptha{45.00} & \deptha{2.50} \\
Muse Spark 1.3 & \deptha{97.50} & \deptha{92.50} & \deptha{82.50} & \deptha{32.50} & \deptha{0.00} \\
\midrule
\depthgrp{Trained models}
Vanilla-4 (non-looped) + CE & \depthv{0.19}{$<$0.01} & \depthv{0.19}{$<$0.01} & \depthv{0.17}{0.01} & \depthv{0.33}{0.02} & \depthv{0.00}{0.00} \\
Chain-of-thought ($\le 2$-hop traces) & \depthv{0.00}{0.00} & \depthv{0.00}{0.00} & \depthv{0.00}{0.00} & \depthv{0.00}{0.00} & \depthv{0.00}{0.00} \\
Loop + CE & \depthv{0.21}{0.02} & \depthv{0.21}{0.02} & \depthv{0.18}{$<$0.01} & \depthv{0.15}{0.02} & \depthv{0.30}{0.09} \\
Loop + CE + anchor + prefix & \depthv{19.07}{489.33} & \depthv{0.25}{0.05} & \depthv{0.09}{$<$0.01} & \depthv{0.00}{0.00} &  \depthv{0.00}{0.00} \\
Loop + CE ($d\!\leq\!32$) & \depthv{99.74}{0.01} & \depthv{0.25}{$<$0.01} & \depthv{0.25}{$<$0.01} & \depthv{0.23}{$<$0.01} & \depthv{0.00}{0.00} \\
Loop + CE/RL ($d\!\leq\!8$) & \depthv{0.15}{$<$0.01} & \depthv{0.19}{$<$0.01} & \depthv{0.15}{$<$0.01} & \depthv{0.08}{0.02} & \depthv{0.33}{0.15} \\
Loop + SFT$\to$RL ($d\!\leq\!8$) & \depthv{0.00}{0.00} & \depthv{0.00}{0.00} & \depthv{0.00}{0.00} & \depthv{0.00}{0.00} & \depthv{0.00}{0.00} \\
\midrule
\depthgrp{Published loop objectives (ported to $\le 2$-hop supervision)}
Recall + prog.\ loss~\citep{bansal2022overthinking} & \depthv{0.19}{$<$0.01} & \depthv{0.19}{$<$0.01} & \depthv{0.21}{$<$0.01} & \depthv{0.42}{0.08} & \depthv{0.75}{0.06} \\
NDR~\citep{csordas2022ndr} & \depthv{0.20}{0.01} & \depthv{0.17}{0.01} & \depthv{0.15}{$<$0.01} & \depthv{0.08}{0.02} & \depthv{0.33}{0.02} \\
Input injection~\citep{fan2025looped} & \depthv{0.18}{$<$0.01} & \depthv{0.22}{$<$0.01} & \depthv{0.25}{$<$0.01} & \depthv{0.00}{0.00} & \depthv{0.25}{0.06} \\
Dynamic recurrence~\citep{kohli2026loop} & \depthv{0.22}{$<$0.01} & \depthv{0.18}{0.01} & \depthv{0.21}{$<$0.01} & \depthv{0.08}{0.02} & \depthv{0.17}{0.02} \\
FPR mixing~\citep{movahedi2026fixedpoint} & \depthv{1.06}{1.20} & \depthv{0.03}{$<$0.01} & \depthv{0.03}{$<$0.01} & \depthv{0.00}{0.00} & \depthv{0.25}{0.19} \\
\midrule
Loop + Clean Wait-CS (ours) & \depthv{99.98}{$<$0.01} & \depthv{\depthbest{100.00}}{$<$0.01} & \depthv{\depthbest{100.00}}{0.00} & \depthv{\depthbest{100.00}}{0.00} & \depthv{\depthbest{100.00}}{0.00} \\
\textbf{Loop + Denoising Wait-CS (ours)} & \depthv{\depthbest{100.00}}{0.00} & \depthv{\depthbest{100.00}}{0.00} & \depthv{\depthbest{100.00}}{0.00} & \depthv{\depthbest{100.00}}{0.00} & \depthv{\depthbest{100.00}}{0.00} \\
\bottomrule
\end{tabular*}
\endgroup
\caption{\textbf{Main comparison across composition depths.} Accuracy (\%). Trained rows report mean (variance across seeds) at 200k updates (CoT and ported published objectives: 200k sample-equivalent updates with matched 25.6M answer queries). Test sets: Appendix~\ref{app:data-protocol}; details: Appendix~\ref{app:main-depth-protocol}.}
\label{tab:main-depth}
\label{tab:main-depth-results}
\label{tab:main-architecture}
\end{table}
\section[Results]{Results\label{sec:experiments}\label{sec:main-construction}}
\subsection{\texorpdfstring{Deep extrapolation in the primary world}{Deep extrapolation in the primary world}}

\paragraph{Two-hop labels support much deeper composition.}
With answer labels of depth at most two, our full-causal loop with Denoising Wait-CS achieves 100.00\% accuracy through depth 1024 and 99.92\% at depth 2048 (1024 times the maximum labeled depth), and Clean Wait-CS achieves 100\% at depths 128, 256, 512, and 1024 and 99\% at depth 2048 (Figure~\ref{fig:frontier-models}). Inference uses frozen weights, full-causal attention, and continuous states at every depth (protocols and architectural variants in Appendices~\ref{app:main-depth-protocol} and~\ref{app:method-variants}).

\paragraph{Trained baselines hit sharp depth walls.}
\label{sec:main-scaling}
Alongside the contextual API decay (Section~\ref{sec:frontier-models}), the shallow answer-only loop and vanilla Transformer fit two-hop composition but collapse to chance from depth three (Table~\ref{tab:main-depth}). Supervising full execution traces in a non-looped 4-layer chain-of-thought Transformer likewise reaches 100.00\% at $d=2$ and 0.00\% at every tested depth from 3 to 128 under autonomous greedy generation, despite 100\% single-step accuracy when invoked externally step by step. With shallow anchors, the loop reaches 78.35\% accuracy at $d=8$ but falls to 0.09\% at $d=128$, whereas both Clean and Denoising Wait-CS reach 100.00\% under the same 200k-update budget. Deeper answer supervision ($d\le 32$) reaches 99.74\% at $d=32$ yet drops to 0.25\% at $d=64$; reward training through $d\le 8$ extends competence only to $d=16$ ($\le 0.33\%$ at $d\ge 256$). Across fixed recurrence budgets $R=1,\ldots,256$, pooled accuracy remained below 1\% for four of the five ported baselines at all tested depths $d\ge 8$, and for FPR mixing at all tested depths $d>32$ (Appendix~\ref{app:ext-ports}). Seed cohorts, baseline protocols, and chain-of-thought diagnostics are detailed in Appendices~\ref{app:training-protocol}, \ref{app:baseline-protocol}, and~\ref{app:ext-ingredients}.

\begingroup
\subsection{Generalization across relation structures, non-bijective navigation, and in-context tables}
\label{sec:cross-problem}

To test whether the same three-term objective generalizes beyond a single fixed permutation graph without deeper answer labels, we evaluate Clean Wait-CS ($\sigma=0$) and Denoising Wait-CS ($\sigma\le 0.1$) across resampled supervision graphs and worlds, sparser two-hop coverage ($k=4$), non-bijective 2D grid navigation with blocked-move self-loops, and dynamic in-context lookup over fresh $L$-row key--value tables supplied in the prompt (Table~\ref{tab:cross-problem}; Appendices~\ref{app:ext-problems}--\ref{app:ext-incontext}). Each task specifies only which positions wait and where outputs are written, keeping all answer supervision at depth $\le 2$. Clean Wait-CS reaches $\ge 99.98\%$ through $d=32$ on every task and $98.40\%\text{--}100.00\%$ at $d=128$ across fixed-world graph, world, and sparsity shifts, but degrades at $d=128$ on non-bijective navigation ($35.17\%$) and in-context tables ($12.43\%$). Denoising Wait-CS closes both gaps, reaching $100.00\%$ at $d=128$ on every fixed-world variant evaluated with this model and on non-bijective navigation and $98.53\%\text{--}99.37\%$ mean accuracy at $d=128$ on $L=8, 12,$ and $16$ dynamic in-context tables. A $2\times 2$ ablation over constructed horizon $D\in\{32,128\}$ and perturbation $\sigma\in\{0,\le 0.1\}$ in Appendix~\ref{app:ext-problems} separates both changes: extending $D$ to $128$ scales entity capacity, whereas $\sigma\le 0.1$ denoising stabilizes non-bijective collisions and denser relations. Section~\ref{sec:main-wait} next examines which state roles and training signals sustain usable representations across loops.

\begin{table}[!ht]
\centering
\fontsize{8}{9.4}\selectfont
\setlength{\tabcolsep}{2.2pt}
\renewcommand{\arraystretch}{1.10}
\newcommand{\cpv}[2]{#1&{\fontsize{6}{7}\selectfont\color{black!55}(#2)}}
\newcommand{\cphdc}[1]{\multicolumn{2}{c@{\hspace{6pt}\extracolsep{\fill}}}{#1}}
\newcommand{\cphdib}[1]{\multicolumn{2}{c@{\hspace{12pt}\extracolsep{\fill}}}{#1}}
\newcommand{\cphdi}[1]{\multicolumn{2}{c@{\extracolsep{\fill}}}{#1}}
\newcommand{\cphdd}[1]{\multicolumn{2}{c@{\hspace{14pt}\extracolsep{\fill}}}{#1}}
\newcommand{\cphdl}[1]{\multicolumn{2}{c@{}}{#1}}
\begin{tabular*}{\linewidth}{@{\extracolsep{\fill}}lr@{\extracolsep{0pt}\,}l@{\hspace{6pt}\extracolsep{\fill}}r@{\extracolsep{0pt}\,}l@{\hspace{12pt}\extracolsep{\fill}}r@{\extracolsep{0pt}\,}l@{\hspace{14pt}\extracolsep{\fill}}r@{\extracolsep{0pt}\,}l@{}}
\toprule
\textbf{(a)} Fixed-world task & \multicolumn{4}{c@{\hspace{12pt}\extracolsep{\fill}}}{Clean Wait-CS ($\sigma=0$)} & \multicolumn{4}{c@{}}{Denoising Wait-CS ($\sigma\le 0.1$)}\\
\cmidrule(lr){2-5}\cmidrule(l){6-9}
\phantom{\textbf{(a)} }($N_E=500, N_R=20$, 200k updates) & \cphdc{$d=32$ (\%)} & \cphdib{$d=128$ (\%)} & \cphdd{$d=32$ (\%)} & \cphdl{$d=128$ (\%)}\\
\midrule
Primary world ($k=8$ successors) & \cpv{99.99}{$<$0.01} & \cpv{100.00}{$<$0.01} & \cpv{100.00}{0.00} & \cpv{100.00}{0.00}\\
Another supervision graph ($k=8$) & \cpv{100.00}{0.00} & \cpv{100.00}{0.00} & \cpv{99.99}{$<$0.01} & \cpv{100.00}{$<$0.01}\\
New relation world ($k=8$) & \cpv{100.00}{$<$0.01} & \cpv{100.00}{0.00} & \cpv{100.00}{$<$0.01} & \cpv{100.00}{$<$0.01}\\
4 trained successors ($k=4$, 80 pairs) & \cpv{99.98}{$<$0.01} & \cpv{98.40}{7.50} & \cpv{100.00}{$<$0.01} & \cpv{100.00}{$<$0.01}\\
Non-bijective 2D grid navigation ($24\times 25$) & \cpv{100.00}{$<$0.01} & \cpv{35.17}{2951.42} & \cpv{100.00}{0.00} & \cpv{$^{\dagger}$100.00}{0.00}\\
\bottomrule
\end{tabular*}
\par\vspace{5pt}
\begin{tabular*}{\linewidth}{@{\extracolsep{\fill}}l*{2}{r@{\extracolsep{0pt}\,}l@{\extracolsep{\fill}}}r@{\extracolsep{0pt}\,}l@{}}
\toprule
\textbf{(b)} Dynamic in-context tables ($1{,}000$ fresh tables/depth) & \cphdi{$d=32$ (\%)} & \cphdi{$d=127$ (\%)} & \cphdl{$d=128$ (\%)}\\
\midrule
$L=8$ rows, Clean Wait-CS ($\sigma=0$, 200k) & \cpv{100.00}{0.00} & \cpv{12.27}{2.82} & \cpv{12.43}{0.34}\\
$L=8$ rows, Denoising Wait-CS ($\sigma\le 0.1$, 200k) & \cpv{99.53}{0.65} & \cpv{98.27}{9.01} & \cpv{98.53}{6.45}\\
$L=12$ rows, Denoising Wait-CS ($\sigma\le 0.1$, 200k) & \cpv{100.00}{0.00} & \cpv{99.50}{0.61} & \cpv{99.23}{1.16}\\
$L=16$ rows, Denoising Wait-CS ($\sigma\le 0.1$, 400k) & \cpv{100.00}{0.00} & \cpv{99.53}{0.65} & \cpv{99.37}{1.20}\\
\bottomrule
\end{tabular*}
\caption{\textbf{Cross-problem generalization from $\le 2$-hop answers.} Accuracy (\%), reporting mean (unbiased variance) across seeds at natural inference ($R=d$). \textbf{(a)} Fixed-world variants and grid navigation. $^{\dagger}$$100\%$ at every depth $d=2,\ldots,128$ in every seed. \textbf{(b)} Accuracy on newly sampled $L$-row key--value tables (chance $1/L$; returning the start entity matches chance at $d=127$; details in Appendices~\ref{app:ext-problems}--\ref{app:ext-incontext}; test sets in Appendix~\ref{app:data-protocol}).}
\label{tab:cross-problem}
\end{table}
\endgroup

\section{Ablation: Which States Need Consistency?}
\label{sec:main-wait}

Waiting is the simplest sufficient \emph{additional} CS constraint in our experiments (Table~\ref{tab:main-wait-roles}; stateless and Full-CS variants in Appendix~\ref{app:method-variants}). Clean Wait-CS reaches 100\% on both held-out-adjacency and random depth-128 chains. Removing the wait term is less reliable: root+hold fails, while root-only succeeds in two of four seeds. Waiting consistency is therefore useful without being necessary for every successful trajectory. These ablations remove long-state CS terms, not the root/wait/hold information in shallow anchors.
\begin{table}[!t]
\newsavebox{\waitrolebox}
\sbox{\waitrolebox}{\small
\setlength{\tabcolsep}{5.5pt}
\renewcommand{\arraystretch}{1.12}
\begin{tabular}{lrr}
\toprule
\shortstack[l]{CS-constrained\\roles} & \shortstack{Mean (\%)\\$d=128$} & \shortstack{Sample\\variance}\\
\midrule
Root & 50.11 & 3319.35\\
Root + hold & 0.24 & 0.12\\
Root + wait & 100.00 & 0.00\\
Root + wait + hold & 100.00 & 0.00\\
Clean Wait-CS & 100.00 & 0.00\\
\bottomrule
\end{tabular}}
\begin{minipage}[b]{0.49\linewidth}
\centering
\raisebox{\dp\waitrolebox}{\usebox{\waitrolebox}}
\end{minipage}\hfill
\begin{minipage}[b]{0.49\linewidth}
\centering
\includegraphics[height=\dimexpr\ht\waitrolebox+\dp\waitrolebox\relax]{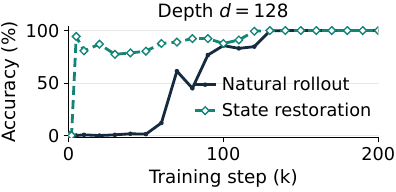}
\end{minipage}
\par\nointerlineskip\vspace{2pt}
\begin{minipage}[t]{0.49\linewidth}
\vspace{0pt}
\caption{\textbf{Waiting-state consistency.} Depth-128 accuracy at 200k updates. All rows retain the full shallow anchor, backbone, prefixes, and CS normalization. Variance is in percentage points squared.}
\label{tab:main-wait-roles}
\end{minipage}\hfill
\begin{minipage}[t]{0.49\linewidth}
\vspace{0pt}
\captionof{figure}{\textbf{State restoration (analysis-only diagnostic).} Depth-128 accuracy. Between loops, reset waiting relations to input embeddings and project new predecessors to their nearest entity embeddings, without gold intermediate answers (Appendix~\ref{app:interface-repair}).}
\label{fig:interface-repair}
\end{minipage}
\end{table}

\begingroup
\paragraph{What intermediate-state restoration diagnoses.}
State restoration in Figure~\ref{fig:interface-repair} is an analysis-only diagnostic that uses no gold intermediate answers. In the formal benchmarks, the standard full-causal loop runs without between-loop projection or state resets (Appendix~\ref{app:standard-loop-details}). Combined restoration already recovers $94.33\%$ of depth-128 chains at 5k updates ($0\%$ natural), and splitting the intervention into \emph{Reset} (restoring unexecuted waiting relations to their input embeddings) and \emph{Projection} (snapping only the newly written state to its nearest entity embedding) separates two failure loci: on an Anchors-only model ($1.00\%$ natural), Projection alone recovers $0\%$ of chains whereas Reset alone recovers $100\%$, locating the failure in drifting waiting relations; conversely, at 120k updates of Clean Wait-CS, Projection alone raises accuracy from $84.67\%$ to $99.33\%$ while Reset alone gives $85.67\%$, placing the remaining error in freshly written entities (Appendices~\ref{app:interface-repair} and~\ref{app:ext-reuse}). Within-checkpoint paired writer--reader interventions similarly separate imperfect entity writes at 120k Wait-CS from degraded waiting contexts in root-only runs (Appendix~\ref{app:writer-reader}).

\paragraph{Ablations of weight sharing, anchors, and consistency.}
Prescribing the wait--execute--hold layout on shallow data is not by itself sufficient for deep extrapolation. Table~\ref{tab:signal-necessity} reports paired ablations of shallow anchors and Wait-CS alongside an untied 32-layer control (eight four-layer step groups without weight sharing, 227M parameters; Appendix~\ref{app:ext-ingredients}). In the paired shared-loop runs, removing Wait-CS reduced mean depth-128 accuracy from $100.00\%$ to $15.59\%$, with high variance across seeds. Removing shallow anchors reduced it to $0.15\%$. The untied Full-CS control scored $0.00\%$ at $d=3,4,8$. These results raise a mechanistic question: have failing models failed to learn the atomic operation, or only failed to preserve usable states across loops?

\begin{table}[!ht]
\centering
\fontsize{8}{9.4}\selectfont
\setlength{\tabcolsep}{2pt}
\renewcommand{\arraystretch}{1.10}
\newcommand{\sigv}[2]{#1\,{\fontsize{6}{7}\selectfont\color{black!55}(#2)}}
\begin{tabular*}{\linewidth}{@{\extracolsep{\fill}}lccccc@{}}
\toprule
Training configuration ($\le 2$-hop labels) & $d=2$ & $d=3$ & $d=8$ & $d=32$ & $d=128$\\
\midrule
Loop + CE + prefix (no anchor, no CS) & \sigv{100.00}{$<$0.01} & \sigv{0.27}{$<$0.01} & \sigv{0.19}{$<$0.01} & \sigv{0.16}{0.01} & \sigv{0.19}{$<$0.01}\\
Loop + CE + anchor + prefix (no CS) & \sigv{99.95}{0.01} & \sigv{99.43}{0.96} & \sigv{94.63}{73.08} & \sigv{42.19}{2618.99} & \sigv{15.59}{715.50}\\
Loop + CE + Wait-CS + prefix (no anchor) & \sigv{99.92}{0.02} & \sigv{97.73}{5.13} & \sigv{20.28}{411.69} & \sigv{0.15}{$<$0.01} & \sigv{0.15}{0.02}\\
Untied 32L + anchor + Full-CS + prefix & \sigv{100.00}{0.00} & \sigv{0.00}{0.00} & \sigv{0.00}{0.00} & n/a & n/a \\
\textbf{Loop + CE + anchor + Clean Wait-CS + prefix} & \sigv{\textbf{100.00}}{0.00} & \sigv{\textbf{100.00}}{0.00} & \sigv{\textbf{100.00}}{$<$0.01} & \sigv{\textbf{100.00}}{0.00} & \sigv{\textbf{100.00}}{0.00}\\
\bottomrule
\end{tabular*}
\caption{\textbf{Training-signal ablations and an untied control.} Accuracy (\%), mean (variance) at 200k updates. Loop rows share matched random initializations across seeds (full depth profiles in Appendix~\ref{app:ext-ingredients}). n/a: the untied control applies identity beyond its eighth step group and cannot execute more than eight steps by construction.}
\label{tab:signal-necessity}
\end{table}
\endgroup

\section{Analysis: From Atomic Competence to Reliable Composition}
\label{sec:analysis}

Unless noted otherwise, the mechanistic probes below examine the minimal generalizing variant (Clean Wait-CS); Figure~\ref{fig:read-tolerance-gate} tracks Denoising Wait-CS directly, and Appendix~\ref{app:ext-tolerance} compares both variants.

\subsection{\texorpdfstring{Learned local execution and interface failure}{Learned local execution and interface failure}}
\label{sec:local-execution}

\begin{figure}[!ht]
\centering
\includegraphics[width=\linewidth]{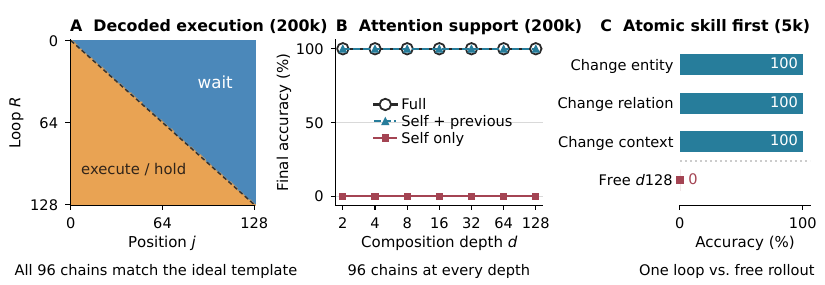}
\caption{\textbf{Learned local composition.} Wait-CS. \textbf{A:} At 200k, all depth-128 probe chains follow the decoded wait--execute--hold template. \textbf{B:} Self-plus-predecessor attention preserves $100\%$ correct answers at every tested depth; self-only gives $0\%$. \textbf{C:} At 5k, operand replacements already yield correct counterfactual one-loop outputs, while free depth-128 execution is at $0\%$. Protocol: Appendix~\ref{app:causal-execution}.}
\label{fig:causal-execution}
\end{figure}

Figure~\ref{fig:causal-execution}A shows an advancing execution frontier with preserved waiting and completed positions in the learned full-causal model: all 96 tested depth-128 trajectories match the decoded template. Restricting every attention block to the current position and its predecessor retains perfect accuracy across tested depths, whereas self-only attention fails (panel B). The learned computation can therefore operate through a local communication path.

Starting from canonical correct internal states, replacing either the predecessor entity or the frontier relation yields the corresponding counterfactual output, whereas replacing distant context leaves it unchanged (panel C). Notably, these one-loop counterfactuals already succeed at 5k updates when free depth-128 rollouts are at $0\%$ accuracy. Execution is likewise gated by operand readiness: inserting a ready entity embedding advances execution ($0\% \to 99.33\%$ at 120k) while reverting the predecessor to a relation suppresses it ($96.00\% \to 0\%$); local updates for a fixed entity--relation pair align across seven positions with mean cosine $0.9995$ at 200k (Appendix~\ref{app:readiness}). Atomic competence and position-shared execution are thus already present; failure must arise at the inter-loop state interface.

\begingroup
\paragraph{Why atomic competence still fails across loops.}
Three progressively sharper tests isolate what breaks between a learned one-hop map and a 128-hop rollout. First, semantic decodability does not guarantee continuous state usability: on canonical write--read events at 200k updates, a non-generalizing CE-only loop decodes $100.00\%$ of intermediate states to the right entity, yet passing those continuous hidden states to the next hop drops accuracy to $56.56\%$ ($100.00\%$ with gold entity embeddings), whereas Clean Wait-CS sustains $100.00\%$ on both (Appendix~\ref{app:state-reuse}; Table~\ref{tab:ext-reuse} in Appendix~\ref{app:ext-reuse}). Second, repairing newly written outputs is insufficient over long horizons: applying DiscoLoop-style output realignment $h_t \leftarrow (1-\alpha)h_t + \alpha E(\hat y_t)$ \citep{fu2026discoloop} across 128 loops (best of ten $\alpha$ and norm-matching settings; Appendix~\ref{app:ext-realign}) solves only $0\text{--}0.67\%$ of depth-128 chains on CE-only and Anchor-only models (and a direct DiscoLoop port scores at most $0.31\%$ at $d\ge 3$), jumping to $99.33\text{--}100\%$ ($100\%$ on Anchor-only) only when unexecuted waiting relations are also reset to clean embeddings. Realigning written entities repairs local handoff when the next relation is fresh, but cannot rescue waiting operations that have already drifted. Third, single-step reuse error does not explain the depth wall: training with Wait-CS alone (no anchors) or anchors alone (no CS) already achieves $99.94\%$ and $100.00\%$ single-step reuse, under which independent per-step compounding \citep[cf.][]{motwani2025h1} would predict depth-128 accuracies of $0.999375^{127}\approx 92.4\%$ for Wait-CS alone and $100\%$ for anchors alone (one-sided 95\% Clopper--Pearson lower bounds of $81\%$ and $92\%$, respectively) rather than the observed chance-level $0.21\%$ and $0.20\%$ (Table~\ref{tab:ext-reuse}), isolating \emph{multi-loop state drift} as the bottleneck.
\endgroup

\subsection{Why does compositional generalization emerge late?}
\label{sec:main-mechanism}

\begin{figure}[!t]
\centering
\includegraphics[width=\linewidth]{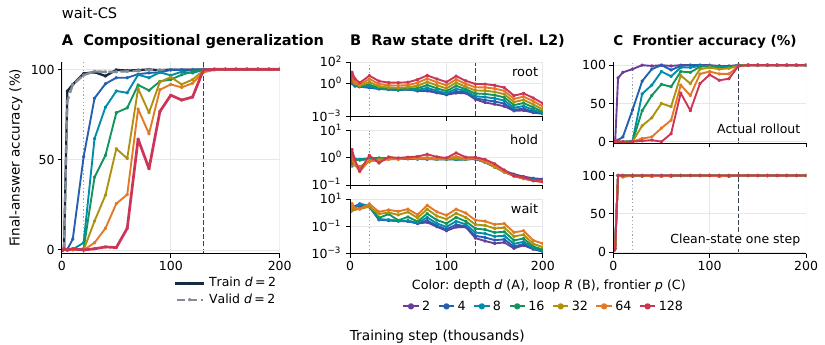}
\caption{\textbf{Delayed compositional generalization and state drift.} Wait-CS. \textbf{A:} Natural accuracy across training checkpoints. \textbf{B:} Cumulative raw relative state displacement at different loop counts. \textbf{C:} Frontier accuracy from clean states versus continuous rollout. Vertical dotted: CS begins; vertical dashed: natural depth-128 monitoring stays above 99\%. Definitions and probe counts: Appendix~\ref{app:checkpoint-mechanism}.}
\label{fig:depth-grokking}
\end{figure}

To explain the geometric transition observed under Wait-CS between 60k and 200k updates in Figure~\ref{fig:depth-state-geometry} (orthographic views in Appendix~\ref{app:depth-state-geometry}), Figure~\ref{fig:depth-grokking} tracks how training-step progress alters loop-step state drift. Shallow fitting and clean one-step execution precede reliable long rollouts. This delay resembles grokking \citep{power2022grokking}, except that what emerges late is extrapolation to depths far beyond the $\le 2$-hop training range rather than generalization to held-out examples from the training distribution. Between 120k and 130k updates, depth-128 monitoring rises from 84.67\% to 99.67\%, while waiting-state displacement at loop 64 falls from 0.961 to 0.285 and fixed-position drift-growth slope drops by $3.2\times$ (Appendices~\ref{app:checkpoint-mechanism} and~\ref{app:centered-drift}). Once Wait-CS activates at 20k, isolated waiting preservation stabilizes first (a residual-aligned identity over $N_R=20$ relations with dense CS supervision), whereas exact Euclidean entity writing across $N_E\times N_R=10{,}000$ pairs (unconstrained by CS at the frontier, left unconstrained in norm by Pre-LN answer CE once one-step argmax saturates, and supervised only on prefix-diluted shallow anchors) lags behind as the main intermediate bottleneck (Section~\ref{sec:main-wait}; Appendices~\ref{app:ext-balance} and~\ref{app:ext-tolerance}). Along uninterrupted rollouts (Figure~\ref{fig:depth-grokking}B), these off-manifold frontier writes also feed downstream state displacement until late anchor refinement and learning-rate decay tighten both channels between 120k and 140k updates; training progress is also non-monotonic (Appendices~\ref{app:ext-balance} and~\ref{app:ext-tolerance}).

\begingroup
\begin{figure}[!t]
\centering
\includegraphics[width=\linewidth]{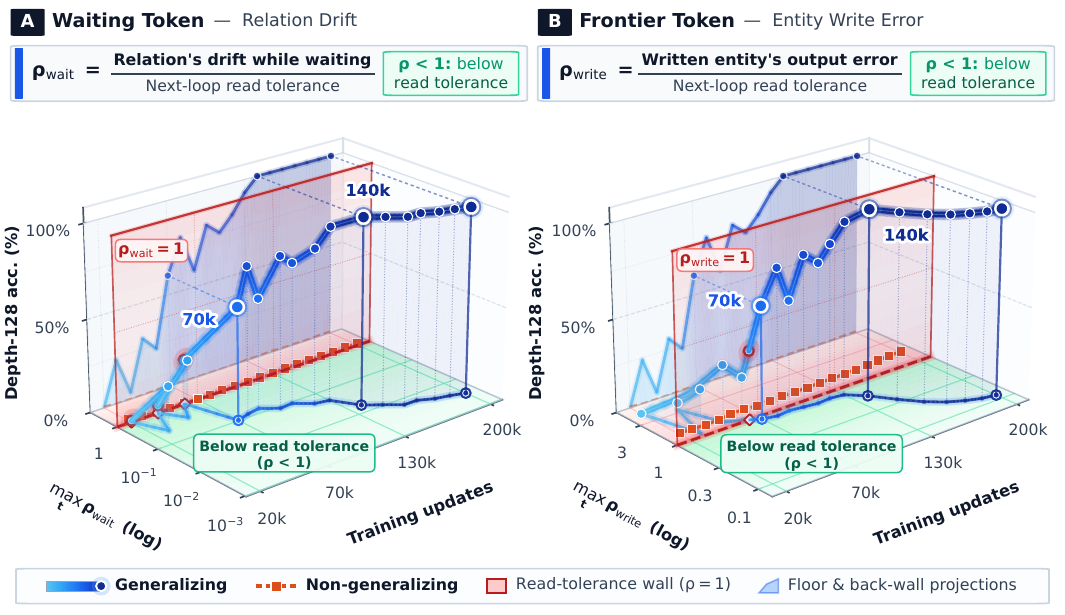}
\caption{\textbf{Write error and waiting drift relative to next-loop read tolerance.} Generalizing Denoising Wait-CS versus non-generalizing CE-only across 20k--200k updates on natural depth-128 chains ($R=d$; medians over chains, red plane: $\rho=1$ read-tolerance boundary). \textbf{A} (\emph{Waiting Token}): worst-case normalized waiting drift $\max_t \rho_{\mathrm{wait}}$ ($t\in[2,128]$). \textbf{B} (\emph{Frontier Token}): worst-case normalized entity write error $\max_t \rho_{\mathrm{write}}$ ($t\in[1,128]$). \textbf{(1)} Over training, Denoising Wait-CS drives $\max_t \rho_{\mathrm{wait}}$ from $1.05$ to $0.0033$ and $\max_t \rho_{\mathrm{write}}$ from $4.49$ to $0.12$, whereas CE-only stalls near or above $\rho = 1$. \textbf{(2)} In the Denoising Wait-CS run shown, both ratios remain below $1$ from 70k onward, and depth-128 accuracy reaches $93.0\%$ at 130k and $100\%$ at 140k--200k (protocol and provenance: Appendices~\ref{app:training-protocol} and~\ref{app:ext-tolerance}).}
\label{fig:read-tolerance-gate}
\end{figure}

Comparing multi-loop state error against single-loop read tolerance separates the onset of deep generalization from full saturation across training (Figure~\ref{fig:read-tolerance-gate}; Appendix~\ref{app:ext-tolerance}). Under single-loop perturbations from clean states, generalizing (Clean and Denoising Wait-CS) and non-generalizing (CE-only) checkpoints share essentially identical read tolerance near the nearest-embedding decision boundary, confirming that the transition lies in what earlier loops write and preserve rather than in a more forgiving reader. Normalizing waiting-relation drift before execution and frontier entity write error by their next-loop read tolerances defines $\rho_{\mathrm{wait}}$ and $\rho_{\mathrm{write}}$, so $\rho = 1$ marks the chain-median $50\%$ single-step failure threshold and $\rho < 1$ places errors below the reader's measured tolerance: whereas CE-only stalls near or above $\rho = 1$ and fails beyond depth two, both Clean Wait-CS and Denoising Wait-CS cross below $\rho = 1$ on both panels at 70k updates (marking generalization onset at $\sim 60\%$--$61\%$ depth-128 accuracy) and sustain $100\%$ accuracy from 140k to 200k once wider safety margins clear the multi-hop tail. Crucially, while Clean Wait-CS enforces point invariance on clean states (yet still damps Gaussian waiting noise; Table~\ref{tab:controlled-attraction}) and undergoes a transient 80k frontier rebound ($\max_t \rho_{\mathrm{write}} = 1.11$, $45.0\%$ accuracy), Denoising Wait-CS keeps both ratios below $1$ from 70k onward and learns active neighborhood contraction. At 200k updates, Denoising Wait-CS recovered from rotations of a waiting relation along its one-loop error direction up to $\lambda=0.8$. At that amplitude, the distance ratio returned to $0.006$ after four loops. By contrast, the CE-only waiting-state distance ratio crossed $1$ even without an applied rotation, reaching $1.05$ after 16 loops. This local recovery may help explain why Denoising Wait-CS outperforms Clean Wait-CS at depth 128 on navigation and eight-row lookup (Table~\ref{tab:cross-problem}). Once inside this contracting regime, Wait-CS also retains completed depth-128 answers through 256 loops, whereas RL baselines that reach high depth-16 accuracy at loop 16 collapse to near zero by loop 32 (Appendices~\ref{app:extended-roles} and~\ref{app:baseline-protocol}).
\endgroup
\FloatBarrier

\section{Discussion and Conclusion}
\label{sec:discussion}
\label{sec:conclusion}

Correctly decoded states can still fail at the next operation. Interface repairs recover long-chain execution before natural generalization, connecting reusable computation to the preservation of usable representations.
\vspace{-4pt}
\paragraph{Relation to prior work.}
Prior recurrent-depth and algorithmic architectures support iterative reuse via shared blocks, explicit copy gates, or structured discrete routing \citep{dehghani2019universal,csordas2022ndr,ito2026circuits,kohli2026loop}, while recent analyses address two-hop bridge misalignment \citep{fu2026discoloop}, bounded fixed-depth hop capacity \citep{ye2026connectivity}, or progressively deeper reinforcement learning for chain-of-thought \citep{motwani2025h1}. Rather than hard-wiring routing gates, projecting intermediate outputs at inference, or supervising deeper rollouts, Wait-CS trains an ordinary full-causal Transformer from $\le 2$-hop answers to preserve and contract waiting-state drift on label-free constructed sequences (Appendix~\ref{app:related-work}).
\vspace{-4pt}
\paragraph{Scope and limitations.}
Our evaluation spans controlled relational worlds through depth 2048 as well as non-bijective navigation and dynamic in-context lookup through depth 128, leaving natural-language reasoning untested. At inference, the full-causal loop uses an externally supplied budget $R=d$: serial one-hop-per-loop execution incurs $O(d^2)$ dense attention per loop and $O(d^3)$ total cost. The model does not learn pointer doubling, which takes $O(\log d)$ parallel rounds. Applying CS also requires specifying a task's state-role layout (which positions wait and where intermediate outputs are written), even though serial execution transfers across problem families (Appendix~\ref{app:ext-scope}). For formal benchmarks, we evaluate the models we trained at fixed training endpoints. Checkpoint selection from shallow validation alone remains open (the frozen waiting-drift rule flags potential collapse when $\Delta_{127}>0.9$ without requiring deep answer labels, Appendix~\ref{app:ext-labelfree}, but serves as a failure detector rather than a selection rule). Finally, shallow anchors prescribe a linear execution schedule as soft targets, leaving autonomous halting and non-chain dependency graphs for future work.

\FloatBarrier
\label{page:main-end}
\clearpage
{\expandafter\def\expandafter\UrlBreaks\expandafter{\UrlBreaks\do\0\do\1\do\2\do\3\do\4\do\5\do\6\do\7\do\8\do\9}\emergencystretch=3em\bibliography{references}}
\bibliographystyle{preprint}
\clearpage
\appendix
\begingroup
\section*{Appendix Overview}

Each appendix addresses a distinct question supporting the main paper:
\begin{itemize}\setlength{\itemsep}{2.5pt}\setlength{\parskip}{0pt}\setlength{\parsep}{0pt}\setlength{\topsep}{2pt}
\item \textbf{Appendix~\ref{app:related-work} (Related Work):} \emph{How does Wait-CS relate to recurrent-depth Transformers, chain-of-thought error bounds, and bridge-state realignment?} Contrasts label-free waiting-state contraction against architectural routing, independent step-error compounding, and two-hop output realignment.
\item \textbf{Appendix~\ref{app:method-details} (Architectures \& Objectives):} \emph{How are the full-causal loop, shallow state anchors, Wait-CS variants, and stateless re-embedding formulated?} Gives exact equations, role masks, and matched 131-token sequence coverage, noting that Clean and Denoising Wait-CS both generalize in the primary world.
\item \textbf{Appendix~\ref{app:results} (Training, Evaluation, \& API Protocols):} \emph{What hyperparameters, seed cohorts, long-chain rules, and frontier-LLM settings govern the benchmarks?} Centralizes optimization schedules, cohort sizes, and API prompts and outcomes.
\item \textbf{Appendix~\ref{app:experiment-details} (Constructive \& Baseline Comparisons):} \emph{Can hard-wired routing solve the task, and why do deeper CE, RL, and ported loop losses stall?} Shows stateless predecessor re-embedding achieves 100\%, whereas deeper-label and RL baselines hit depth or persistence walls.
\item \textbf{Appendix~\ref{app:mechanistic-evidence} (Mechanistic \& Causal Probes):} \emph{Does the loop learn a local, readiness-gated atomic operator, and how does state drift evolve over training?} Validates local two-token execution, readiness gating, decode-versus-reuse separation, and late-training drift suppression.
\item \textbf{Appendix~\ref{app:ext} (Signal Ablations \& Cross-Problem Generalization):} \emph{How do the tested training configurations affect depth extrapolation, and does the same $\le 2$-hop loss transfer to new tasks?} Among the four matched loop configurations, only the one combining shallow anchors and Wait-CS achieved near-perfect mean accuracy at depth 128. The cross-task experiments demonstrate transfer across graph, world, and sparsity shifts, non-bijective 2D navigation, and dynamic in-context tables.
\item \textbf{Appendix~\ref{app:ext-2} (Read-Tolerance Gate \& Contraction Diagnostics):} \emph{How do waiting drift and write error relate to depth generalization?} Shows that single-loop read tolerance is essentially the same across generalizing and non-generalizing models (50\% misread near the angular midpoint) and that in both tracked Wait-CS runs, depth-128 accuracy rises sharply when the two error ratios first fall below $1$, with Denoising Wait-CS inducing active four-loop contraction.
\end{itemize}
\vspace{0.3pc}
\endgroup

\section{Extended Related Work}
\label{app:related-work}

\paragraph{Compositional generalization.}
SCAN and COGS evaluate systematic recombination through controlled distribution shifts, revealing generalization gaps that standard IID evaluation can miss \citep{lake2018systematicity,kim2020cogs}.
Performance on these benchmarks is sensitive to positional representations, embedding scaling, and training choices such as early stopping \citep{csordas2021detail}.
A closer task family is Compositional Table Lookup, which studies compositions of symbolic functions \citep{liska2018memorize}.
CTL++ tests unseen combinations of known function groups and analyzes whether their learned representations remain compatible across compositions \citep{csordas2022ctl}.
For implicit relational reasoning, \citet{yao2025implicit} demonstrate multi-hop composition, with training-data and model-depth requirements increasing with hop count in their controlled setting.
Our task separately tests unseen relation adjacencies and greater composition depth while keeping atomic knowledge fixed.
Random entity prefixes diversify token positions during training.

\paragraph{Recurrence and control flow.}
Universal Transformers combine transformations shared across recurrent steps with adaptive computation at individual positions \citep{dehghani2019universal}.
\citet{fan2025looped} show that looped Transformers can learn iterative solutions that generalize to longer algorithmic inputs.
\citet{kohli2026loop} demonstrate systematic compositional generalization, including to longer relation chains, using logit-lens probes and activation patching to analyze the role of intermediate entities.
They also show that excessive recurrence can degrade predictions.
The Neural Data Router addresses execution order through copy gates and geometric attention, allowing states to remain unchanged until they are ready to be processed \citep{csordas2022ndr}.
Our full-causal loop learns state preservation through shallow state anchors and constructed-state consistency (CS).
It retains standard causal attention without dedicated copy gates or enforced predecessor routing.

\paragraph{Reusing computed states and long-horizon errors.}
For two-hop questions, DiscoLoop shows that a bridge entity can be decodable after one loop while remaining misaligned with that entity's input embedding, and that injecting a realigned discrete embedding at every position and loop nearly closes the two-hop generalization gap \citep{fu2026discoloop}. Extending beyond two-hop output realignment, we introduce constructed-state consistency and show over 128 loops that realigning written outputs alone does not repair CE-only or anchor-only models unless waiting relations are also preserved (Appendix~\ref{app:ext-realign}). For autoregressive chains of thought, \citet{motwani2025h1} show that independent per-step error bounds fail to explain long-horizon degradation in pretrained language models and train horizon-dependent skills via reinforcement learning on progressively longer problems. \citet{ye2026connectivity} relate model depth to graph-connectivity capacity in the Disentangled Transformer and show how training beyond that capacity induces a degree-based heuristic. Here, failing looped models already possess both sufficient recurrent capacity (one shared loop per hop) and accurate single-step execution; we localize their long-horizon failure to waiting- and completed-state drift and resolve it with shallow state anchors and a label-free consistency objective (Appendix~\ref{app:ext-reuse}).

\paragraph{Reusable local computation.}
\citet{cai2017recursion} use recursive decomposition to make verification of learned neural programs tractable.
\citet{ito2026circuits} demonstrate compositional generalization from shallow to deeper arithmetic, Boolean, and ListOps expressions with autonomous halting. Their approach uses depth-sensitive masks, hard attention, discrete states, and gated updates that preserve inactive positions.
Our architectural experiments learn a predecessor-only interface with stateless re-embedding. The full-causal experiments instead learn preservation through state objectives, retaining ordinary causal attention and continuous hidden states at inference.

\paragraph{Stability and recovery during computation.}
Deep equilibrium models define representations through input-conditioned fixed-point equations and train via implicit differentiation \citep{bai2019deq}.
In recurrent algorithm learning, \citet{bansal2022overthinking} combine input recall and progressive training to avoid overthinking, and examine recovery from perturbed or replaced internal states.
\citet{anil2022path} connect generalization to harder instances with path independence: convergence to the same limiting behavior from different initial states for a fixed input.
\citet{labovich2026stability} analyzes the local attractivity of fixed points, input dependence, and parameter-space geometry in looped Transformers.
Equilibrium Reasoners distinguish solution-aligned from spurious attractors and use randomized initialization and noise injection to make correct solutions easier to reach \citep{huang2026equilibrium}.
Fixed-Point Reasoners combine architectural stabilization with convergence-based adaptive computation \citep{movahedi2026fixedpoint}.
In full-causal models, correct one-step execution from clean states can coexist with failed long-chain computation.
One-step consistency can also improve while multistep recovery and long-chain accuracy deteriorate.

\paragraph{Consistency and neighborhood robustness.}
Denoising autoencoders reconstruct clean inputs from corrupted observations \citep{vincent2008denoising}, whereas contractive autoencoders penalize the encoder's input Jacobian to encourage locally insensitive representations \citep{rifai2011contractive}.
For recurrent algorithm learning, \citet{bear2024rethinking} use Lipschitz constraints to stabilize iterative computation.
CS trains selected positions to preserve their input states while leaving the executing frontier free to update.
Shallow answer and state-anchor losses teach execution, while CS supplies the preservation objective.
Denoising Wait-CS extends this approach to perturbed constructed states and improves compositional generalization on long chains in non-bijective navigation and dynamic in-context lookup (Appendix~\ref{app:ext}).

\section{Architectures and Training Objectives}
\label{app:method-details}

This appendix specifies the learned architectures and losses summarized in Section~\ref{sec:method}.

\subsection{Predecessor-only stateless re-embedding}
\label{app:reembed-details}

Two architectural re-embedding variants, denoted Modes~2 and~3, make each local computation stateless with respect to its own history. Let $c_i=E(r_i)$ be the original relation embedding, $c_0=E(x)$, and $s_i^t$ the state communicated after loop $t$. At every loop, the position's query and residual input are reset to $c_i$; keys and values come from the previous communication states. A strict singleton mask allows position $i>0$ to read only $i-1$, with the root reading itself; this predecessor-only routing is stricter than a self-plus-predecessor attention window. The model uses a single shared, pre-layer-normalized Transformer block with GELU, width 768, 12 heads, and no positional encoding. Its attention and feed-forward weights, entity embeddings, and relation embeddings are learned.

For a relation position, denote the resulting block output by
\begin{equation}
 \begin{aligned}
 o_i^{t+1}&=B_\theta(c_i;s_{i-1}^t),\\
 p_i^{t+1}&=\operatorname{softmax}\!\left(E_{\mathcal E}^{\top}\operatorname{LN}_f(o_i^{t+1})\right),\qquad
 u_i^{t+1}=E_{\mathcal E}p_i^{t+1}.
 \end{aligned}
 \label{eq:learned-reembed}
\end{equation}
where the columns of $E_{\mathcal E}$ are the learned entity embeddings and the softmax is restricted to entities. The communication rules are
\begin{equation}
 s_i^{t+1}=\begin{cases}
 c_i+u_i^{t+1},&\text{mode 2},\\
 u_i^{t+1},&\text{mode 3},
 \end{cases}
 \qquad s_0^t=c_0.
 \label{eq:reembed-modes}
\end{equation}
The final answer is decoded from the current block output. Re-embedding is a differentiable expectation, not an argmax, nearest-embedding projection, or insertion of a gold intermediate value. Mode~3 gives a computed predecessor value the same representational form as a raw entity input, up to its soft probability mixture. Mode~2 retains the predecessor's original relation embedding in that message, although the receiving position already receives its own relation separately.

\paragraph{Training the stateless models.}
Both stateless modes train with final-answer CE on atomic and two-hop queries. Each update uses 32 direct atomic queries, 16 width-two sources rendered as 32 additional atomic queries, and 64 two-hop queries. Answers are supervised at loop 1 for atomic queries and loop 2 for two-hop queries, without intermediate-state or anchor targets. Both use 200,000 AdamW \citep{loshchilov2019decoupled} updates, 2,000 warm-up updates, linear learning-rate decay, and final-checkpoint evaluation. Inference uses the externally supplied budget $R=d$. Results and tested answer retention appear in Appendix~\ref{sec:constructive-results}.

\subsection{Standard full-causal loop and shallow answer labels}
\label{app:standard-loop-details}

The full-causal model repeatedly applies four Transformer blocks with residual connections, GELU \citep{hendrycks2016gelu}, layer normalization \citep{ba2016layernorm}, and rotary position embeddings \citep{su2021roformer}. It reads the final position after $R=d$ loops without test-time projection, state resets, a hard predecessor mask, or an explicit readiness channel. Numerical architecture and optimization settings appear in Appendix~\ref{app:training-protocol}.

\paragraph{Shallow answers and state anchors.}
Answer-supervised training uses atomic queries and depth-two compositions. The shallow computation runs for four loops; a depth-$d$ answer contributes cross-entropy at $t=d,d+1,d+2$. For the $j$-th relation after the root, the anchor target is its original relation embedding when $t<j$ and the embedding of its true prefix value $v_j$ when $t\ge j$. The index $j$ excludes prepended entity tokens; the root retains its original entity target. In the loss below, $\mathcal V$ indexes all valid, nonpadding token locations across the batch, with each $i$ identifying both a sample and its token position. The target $A_i^t$ is aligned with $H_i^t$ at that location:
\begin{equation}
 \mathcal L_{\mathrm{anchor}}
 =\frac14\sum_{t=1}^{4}
 \frac{\sum_{i\in\mathcal V}\|H_i^t-\operatorname{sg}(A_i^t)\|_2^2}
 {\sum_{i\in\mathcal V}\|\operatorname{sg}(A_i^t)\|_2^2},
 \label{eq:anchor}
\end{equation}
where $\operatorname{sg}$ stops gradients through targets drawn from the model's current input embeddings. Completed-value targets reuse the known atomic value $v_1$ and two-hop answer $v_2$; all other targets copy their input token embeddings. These soft state and timing constraints encourage computed outputs to match the entity input format used by subsequent operations. Targets enter the loss only and are never substituted into the forward trajectory.

\paragraph{Entity prefixes.}
We prepend 0--128 random entity tokens to shallow queries, sampling the prefix length uniformly. Including the root and at most two relations, this branch has at most 131 input tokens. The chain's local execution clock starts at its root, while its physical positions shift. Prefix tokens are anchored to their own detached input embeddings. This augmentation exposes shallow computation to later positions and entity-rich contexts resembling completed prefixes, without additional answer labels.

\subsection{Constructed-state consistency and role masks}
\label{app:cs-details}

The standard CS branch uses depth $D=32$ (33 token positions), no additional entity prefix, and one application of $F_\theta$. For each synthetic chain, sample the number $q<D$ of completed positions. From update 20,000, each update adds 32 synthetic chains: the root entity is uniform over all entities, the $D$ relations are i.i.d.\ uniform over all relations (adjacent pairs need not be trained pairs), $q$ is uniform on $\{0,\ldots,D-1\}$, and the entities at positions $1,\ldots,q$ are i.i.d.\ uniform and independent of the relations. The detached input $S$ contains an entity embedding at the root, independently sampled entity embeddings at positions $1,\ldots,q$, and relation embeddings at positions $q+1,\ldots,D$. These sampled entities need not equal any true prefix values. No target is supplied for the executing frontier $q+1$; preservation targets copy the sampled input embeddings.

The normalized squared displacement in Equation~\eqref{eq:cs} is
\begin{equation}
 \delta(a,b)=\frac{\|a-b\|_2^2}{\max\{\|a\|_2^2+\|b\|_2^2,\epsilon_{\mathrm{num}}\}},
\end{equation}
with a positive numerical safeguard $\epsilon_{\mathrm{num}}$. Full-CS selects every nonfrontier position, including the root; Wait-CS selects only $i>q_b+1$. Every role ablation uses $N_{\mathrm{CS}}=\sum_{b,i}\mathbb I[i\ne q_b+1]$, without renormalizing by the number of selected roles. The output norm in the residual denominator remains differentiable, while $S$ is detached.

Across the role ablations in Section~\ref{sec:main-wait}, ``root'', ``root+wait'', and ``root+hold'' retain root CS alongside the shallow anchor, whereas \textbf{Clean Wait-CS} ($\sigma=0$, $D=32$) removes both root and hold CS while keeping the same waiting-role weight, normalization $N_{\mathrm{CS}}$, and shallow anchor. Root and hold outputs can still affect waiting outputs through causal attention without a direct CS penalty.

CS supplies a state format and frontier role. Identity dynamics can achieve zero CS loss without executing a relation; conversely, correct atomic outputs do not ensure reusable natural trajectories.

\textbf{Denoising Wait-CS} extends this one-loop objective by adding row-level Gaussian perturbations with relative scale drawn uniformly from $[0, 0.1]$ ($\sigma\le 0.1$) to constructed completed and waiting states on synthetic chains of depth $D=128$ (129 tokens), while still training only the waiting positions ($i > q_b+1$) to return to their clean input embeddings $S_{b,i}$. Shallow prefix augmentation already extends all runs to 131 input tokens (matching the 129 tokens of a $d=128$ query) and both constructed lengths ($D=32$ and $D=128$) achieve near-perfect generalization in the primary world, while Denoising Wait-CS pairs $\sigma\le 0.1$ perturbations with $D=128$ as a single fixed recipe for harder tasks (factorized in the $2\times 2$ ablation of Table~\ref{tab:ext-2x2} in Appendix~\ref{app:ext-problems}).

\section{Training and Evaluation Protocols}
\label{app:results}

\subsection{Dataset and query distributions}
\label{app:data-protocol}

The primary world contains 500 entities and 20 independently sampled permutation relations. An 8-regular directed graph defines 160 supervised relation pairs. Training includes all 10,000 atomic facts and all 500 starting entities for each supervised pair, giving 80,000 depth-two questions. Validation uses 20 disjoint pairs and 50 starts per pair; the remaining 220 pairs form the unseen-adjacency pool. Test generation uses a separate random seed and removes duplicate inputs within each depth--distribution cell.

In \texttt{all\_seen}, every adjacent relation pair is a training edge; depth-two queries therefore check fit on training support. In \texttt{one\_new}, exactly one adjacency comes from the test pool, at a varying position, and all others are training edges. In \texttt{random}, the first relation is uniform and each subsequent relation is drawn uniformly among the 19 relations that do not form a validation adjacency (matching uniform rejection sampling over valid sequences without exponential rejection on long chains). Entities and relations may repeat, including in cycles. These distributions share one atomic world. Constructed CS states can contain relation contexts outside the answer-training graph. Table~\ref{tab:eval-sets} lists every test set. Questions are shared across seeds, and pooled cells weight distributions equally within each seed.

\begin{table}[!ht]
\centering\small
\setlength{\tabcolsep}{4pt}
\begin{tabular}{@{}ll>{\raggedright\arraybackslash}p{0.42\linewidth}@{}}
\toprule
Evaluation & Distributions & Questions per depth and seed\\
\midrule
Table~\ref{tab:main-depth}, $d\le 128$ & \texttt{all\_seen}, \texttt{random} & 5,000 (chain-of-thought: 1,000 per distribution, all three)\\
Table~\ref{tab:main-depth} and long chains, $d\ge 256$ & \texttt{all\_seen}, \texttt{random} & Wait-CS: 100 each at $d\le 1{,}024$, 200 each at $d=2{,}048$; Vanilla and RL: 200 each; CE: 1,000 each ($d=256$)\\
Other fixed-world tables, $d\le 128$ & all three & 5,000 each\\
Role comparisons (Appendix~\ref{app:extended-roles}) & \texttt{all\_seen}, \texttt{random} & 5,000 each; retention probes: 100 each\\
Stateless re-embedding & \texttt{all\_seen}, \texttt{random} & 5,000 each at $d\in\{2,3,4,8,16,32,64,128\}$; budget sweep: first 500 per cell\\
In-context tables & fresh $L$-row tables & 1,000 tables\\
API models & \texttt{all\_seen}, \texttt{random} & 20 each, no seeds (Appendix~\ref{app:api-protocol})\\
\midrule
Diagnostic set & all three & 300 fixed depth-128 chains (100 each)\\
Probe set & all three & 96 chains at each $d\in\{2,4,8,16,32,64,128\}$ (32 each)\\
Training monitors & all three & 100 each at every depth $d\ge 3$\\
Long-continuation probe & all three & 60 depth-128 chains (20 each)\\
\bottomrule
\end{tabular}
\caption{\textbf{Test sets.} ``All three'' denotes \texttt{all\_seen}, \texttt{one\_new}, and \texttt{random}; \texttt{random} excludes validation adjacencies. The diagnostic and probe sets serve the mechanistic analyses and training monitors.}
\label{tab:eval-sets}
\end{table}

\subsection{Full-causal training}
\label{app:training-protocol}

The main full-causal backbone has four Transformer blocks, hidden width 768, 12 heads, GELU, tied input/output embeddings, full causal attention, rotary position embeddings \citep{su2021roformer}, and no dropout. Its 28,756,225 parameters include an unused 769-parameter stopping head. AdamW uses learning rate $10^{-4}$, weight decay 0.01, 2,000 warm-up updates, linear decay to zero at 200,000 updates, and gradient clipping at 1.

Each update contains 128 shallow answer queries: 32 atomic queries, 32 independently rendered atomic queries from 16 paired source rows, and 64 depth-two queries. The model performs four loops, with atomic answer CE at loops 1--3 and depth-two CE at loops 2--4. The anchor has weight 1, and random entity prefixes have length 0--128. Anchor and CS definitions are given in Appendix~\ref{app:method-details}.

CS starts at update 20,000 with weight 1, using 32 constructed sequences per update: Clean Wait-CS uses unperturbed sequences ($D=32$), and Denoising Wait-CS uses perturbed sequences ($\sigma\le 0.1$, $D=128$; Appendix~\ref{app:cs-details}). Role ablations retain the common normalization and shallow anchor. The matched CE-only control retains the CE schedule, prefixes, optimizer, and endpoint but omits anchor and CS. Baseline-specific schedules appear in Appendix~\ref{app:baseline-protocol}.

\paragraph{Seeds.}
\label{app:seed-policy}
Unless otherwise noted, results average three training seeds, which are independent of the world and supervision-graph seeds.

\subsection{Evaluation provenance}
\label{app:provenance}

Formal accuracies evaluate fixed training endpoints rather than maxima selected on deep test sets: 200,000 updates for primary-world and navigation runs (or sample-equivalent schedules where noted in Appendices~\ref{app:baseline-protocol} and~\ref{app:ext-ingredients}) and 400,000 updates for 16-row in-context lookup (Appendix~\ref{app:ext-incontext}). Mechanistic probes and training monitors are reported separately from formal evaluations.

\subsection{Main comparison and statistics}
\label{app:main-depth-protocol}

Test sets are listed in Table~\ref{tab:eval-sets}; seeds share questions and are not independent world replications.

Seed cohort sizes follow Appendix~\ref{app:seed-policy} (three seeds for Clean Wait-CS in Table~\ref{tab:main-depth}).

Trained models use frozen weights and no evaluation prefix. All looped rows, including RL, are read at forced $R=d$; Vanilla applies its four distinct blocks once. Except for dense CE and RL, no training example carries an answer label deeper than two hops: prepended entity prefixes (0--128 tokens, yielding inputs up to 131 tokens) leave shallow answers unchanged, and constructed CS sequences carry no answer supervision. Because standard RoPE degrades at relative token distances beyond this training range, long-chain evaluations at $d>128$ cap RoPE relative distances at 128 while leaving the full causal attention mask unchanged. The long-chain evaluations use new depth-$d$ chains, whereas retention probes continue an already completed depth-128 query. Architecture and training schedules are specified in Appendices~\ref{app:method-details} and~\ref{app:baseline-protocol}.

API rows have no seed-variance estimate. They receive the fact table in context, whereas trained models learn the fixed world. The comparison therefore uses different knowledge access and compute budgets. Prompts, model settings, and scoring are specified in Appendix~\ref{app:api-protocol}.

\paragraph{Mean and variance.}
For $N$ seed accuracies $a_s$ expressed as percentages, tables report $\bar a=N^{-1}\sum_s a_s$ and the unbiased sample variance $(N-1)^{-1}\sum_s(a_s-\bar a)^2$ in parentheses when $N\geq2$. Variance is measured in percentage points squared and describes seed spread, not query-sampling uncertainty. A dash denotes an unevaluated cell.

\subsection{API evaluation}
\label{app:api-protocol}

\paragraph{Information supplied to the models.}
Every API request includes the complete relational world as a fixed text prefix, followed by a user message describing the task and giving one query. The table contains all 10,000 relation--entity facts, plus one header line (170,105 characters), over entities \texttt{E000}--\texttt{E499} and relations \texttt{R00}--\texttt{R19}. Facts are grouped by relation and sorted by input entity. The fact table uses the same relation map as the trained-model world. A line such as \texttt{E190 R05 -> E304} states one atomic transition. Every relation is a permutation, so the table supplies exactly one output for each entity--relation input.

The fact prefix and instruction template are the same across all reported high-reasoning runs. Only the query line changes. There are no few-shot examples, task tools, or fallback models. No sampling parameters are explicitly supplied. The API models must retrieve and compose facts from context; the loop models instead acquire the fixed world through training. The labels \texttt{all\_seen} and \texttt{random} refer to the loop training graph's relation adjacencies, not to known or unknown API pretraining examples. The pooled API score cannot isolate the effect of held-out adjacencies.

\paragraph{User-message template.}
The evaluation protocol provides the following text, with only the final query substituted. The identifier \texttt{E999} in the format instruction is deliberately outside the entity set, so copying it does not yield an accidentally correct answer.
\begin{quote}
\small\raggedright
The table above is complete: every relation is a function defined on every entity, and for every entity and every relation exactly one line exists.\\
Below is a query: a start entity followed by a sequence of relations. Apply the relations one after another, starting from the start entity: the first relation to the start entity, the second relation to the result, and so on.\\
Answer with a single line of the form \texttt{"ANSWER: E999"} containing the final entity. Do not write anything else.

\texttt{QUERY: <start entity> <relation 1> <relation 2> ... <relation d>}
\end{quote}
The instruction requests only a visible final answer; it does not disable hidden reasoning. For example, \texttt{QUERY: E190 R05 R08 R09 R02} has answer \texttt{ANSWER: E054}. The intermediate path is not included in the query. Longer chains add relation names while leaving the fact prefix unchanged.

\paragraph{API settings and budgets.}
GPT-6 Sol and Muse Spark 1.3 use OpenRouter with high reasoning effort. Table~\ref{tab:api-request-settings} reports the available interface settings, output limits, and depth-four prompt lengths. Output ceilings cover hidden reasoning and the visible answer; they do not equalize inference budgets.

\begin{table}[!ht]
\centering\small
\setlength{\tabcolsep}{4pt}
\begin{tabular}{llrr}
\toprule
Model identifier & Interface & \shortstack{Requested\\output cap} & \shortstack{Prompt tokens\\at $d=4$}\\
\midrule
\texttt{gpt-6-sol} & OpenRouter & --- & ---\\
\texttt{claude-opus-5-5} & Messages (streaming) & 128,000 & 110,214\\
\texttt{gemini-3.8-flash} & GenerateContent & 65,536 & 130,154\\
\texttt{deepseek-flash} & Chat Completions & 393,216 & 80,168\\
\texttt{muse-spark-1.3} & OpenRouter & --- & ---\\
\bottomrule
\end{tabular}
\caption{Recorded API settings. All five runs request high reasoning effort. Dashes denote unavailable token limits or counts; displayed caps are not matched compute budgets.}
\label{tab:api-request-settings}
\end{table}

Claude Opus 5.5 receives the table in the system text, with ephemeral prefix caching and \texttt{output\_config.effort="high"}. Gemini 3.8 Flash uses \texttt{system\_instruction} and \texttt{thinking\_level=HIGH}, with automatic function calling disabled. DeepSeek-V4.1-Flash uses the system message, \texttt{reasoning\_effort="high"}, and enabled thinking. Gemini 3.8 Flash and DeepSeek-V4.1-Flash use provider prefix caching. The first request populates the cache, followed by concurrency four for Claude Opus 5.5/Gemini 3.8 Flash and 16 for DeepSeek-V4.1-Flash. Caching supplies no intermediate answers.

\paragraph{Sampling and scoring.}
The API evaluation contains 40 first-pass requests for each of five models at each of twelve depths $2,3,4,8,\ldots,2048$: 480 requests per model. Every reported API cell is complete. Each API cell pools 20 \texttt{all\_seen} and 20 \texttt{random} queries, giving a balanced 1:1 mixture. Figure~\ref{fig:frontier-models} and Table~\ref{tab:main-depth} convert the supplied integer counts to percentages; no uncertainty bands or API variance estimates are reported. The evaluator takes the last case-insensitive \texttt{ANSWER: E<number>} match, allowing formatting characters after the colon. If absent, it takes the last entity identifier in visible text and flags the missing answer line. Accuracy therefore measures the parsed final entity. Refusals and output-limit stops remain in the denominator and count as incorrect.

Only Claude Opus 5.5 is affected by safety refusals in this cohort, and every non-refused Claude Opus 5.5 answer is correct. Refusals therefore explain its accuracy decline; selected retries of refused queries are excluded. The trained-model evaluation protocol appears in Appendix~\ref{app:main-depth-protocol}. Table~\ref{tab:api-outcomes} gives the outcome counts behind Figure~\ref{fig:frontier-models}. The panel shows a practical reliability gap, not a matched compositional advantage: knowledge access, inference protocol, and compute differ from those of the trained loops.

\begin{table}[!ht]
\centering\small
\setlength{\tabcolsep}{4pt}
\begin{tabular}{lcl}
\toprule
Model & Correct at $d=128$ / 256 / 512 / 1,024 / 2,048 & Failures at $d=2{,}048$\\
\midrule
Claude Opus 5.5 & 38 / 28 / 9 / 2 / 2 & 38 refusals\\
GPT-6 Sol & 32 / 27 / 11 / 2 / 0 & 17 output-limit stops, 23 wrong\\
Gemini 3.8 Flash & 37 / 31 / 24 / 21 / 10 & 11 output-limit stops, 19 wrong\\
DeepSeek-V4.1-Flash & 32 / 18 / 1 / 0 / 0 & 40 wrong\\
Muse Spark 1.3 & 33 / 13 / 0 / 0 / 0 & 40 wrong\\
\bottomrule
\end{tabular}
\caption{\textbf{API outcome counts.} Correct answers of 40 requests per depth, and failure types at depth 2,048. Every non-refused Claude Opus 5.5 answer is correct at every depth (359 correct, 121 refusals of 480).}
\label{tab:api-outcomes}
\end{table}

\section{Supporting Comparisons}
\label{app:experiment-details}

The comparisons below complement the main tables. The stateless architecture and the full-causal loop use different structural priors but the same 200,000-update endpoint; each recipe is specified separately.

\subsection{Architectural re-embedding from shallow answers}
\label{sec:constructive-results}

The stateless models use the learned predecessor interface in Appendix~\ref{app:reembed-details}: one shared block, width 768, 12 heads, NoPE, and approximately 7.49M parameters. Modes~2 and~3 both train for 200,000 updates on atomic and two-hop answers. For each mode we test both $k=8$ and $k=1$, where $k$ is the number of trained relation successors per relation. All runs reach $100\%$ accuracy at every evaluated depth. Appendix~\ref{app:method-variants} compares the architectural and full-causal approaches.

For the $k=8$ stateless runs, a subset of questions is also evaluated at budgets $R\in\{1,2,4,8,16,32,64,128,256\}$; each run reaches $100\%$ at every budget $R\geq d$. This tests retention of completed answers on repeated questions, with the loop budget supplied externally. The stateless architecture builds preservation and predecessor routing into its update; full-causal CS instead learns preservation through shallow anchors and synthetic states. Their different architectures and training recipes demonstrate two successful design routes rather than a matched single-factor comparison.

\subsection{Architectural and consistency variants}
\label{app:method-variants}

Stateless re-embedding, Full-CS, and Wait-CS support repeated composition from atomic and two-hop answer labels. Stateless mode~3 supplies a fixed own-token input and predecessor-only re-embedded messages; its balanced-mixture evaluation is reported in Appendix~\ref{sec:constructive-results}. Full-CS and Wait-CS use full-causal continuous inference, differing in which synthetic-state roles receive preservation targets; their depth-128 comparison appears in Appendix~\ref{app:extended-roles}. All variants evaluate the 200,000-update endpoint under the seed cohorts in Appendix~\ref{app:seed-policy}.

\subsection{Baseline training and evaluation}
\label{sec:vanilla-baselines}
\label{app:baseline-protocol}
\label{app:extended-baselines}

The trained baselines use the same relational world as the proposed model and 200,000 (or 200,000 sample-equivalent) updates. Table~\ref{tab:main-depth} reports final endpoints with the sampling and seed counts specified in Appendices~\ref{app:data-protocol} and~\ref{app:seed-policy}. Looped models use forced $R=d$ at evaluation; Vanilla-4 applies its four distinct blocks once.

\paragraph{Shallow-answer controls.}
Vanilla-4 has width 768 and approximately 28.8M parameters and learns atomic and two-hop answers with CE. The matched answer-only loop retains the four shared blocks, RoPE, random entity prefixes up to 128, optimizer, and four-loop shallow answer schedule, with CE at $t=d,d+1,d+2$, while removing anchor and CS. The anchor-only condition restores the shallow state targets but omits CS. All shallow-answer controls evaluate the 200k-update endpoint under the seed cohorts in Appendix~\ref{app:seed-policy}.

\paragraph{Dense answer supervision.}
Dense CE retains RoPE and entity prefixes but uses answer loss alone. It adds 10,000 distinct chains at every depth 3--32, for 300,000 additional chains. Each update contains 128 shallow and 30 deep rows; CE is applied at loops $d,d+1,d+2$. This schedule performs approximately 1,097 row-loops per update (versus 512 for shallow CE), with inputs up to 131 tokens (versus 129 for a depth-128 query).

\paragraph{Reward supervision.}
Both main-table RL conditions use four shared blocks, NoPE, and no anchors, CS, re-embedding, or entity prefixes. They add 16 reward queries at each depth 3--8 from pools of 10,000 distinct chains per depth. Joint CE/RL retains shallow CE and begins deeper correctness rewards at update 10k. SFT$\to$RL uses 20k updates of shallow SFT, then reward-only training with a gated computation cost of 0.02. Each query supplies eight sampled stopping-time/answer pairs for one on-policy gradient update with group-normalized correctness rewards and no reference-policy KL term.

\paragraph{Published loop objectives.}
Five rows of Table~\ref{tab:main-depth} port published recurrent-depth objectives to the same world and the same shallow training rows: atomic, width-2, and depth-2 answers only. These objectives are recall with progressive loss \citep{bansal2022overthinking}, the Neural Data Router's copy gates and geometric attention \citep{csordas2022ndr}, input injection at every loop \citep{fan2025looped}, dynamic recurrence \citep{kohli2026loop}, and the input mixing between loops of Fixed-Point Reasoners \citep{movahedi2026fixedpoint}. Each uses 200,000 sample-equivalent updates (25.6M shallow answer queries, run at $4\times$ batch size [512 queries/step] with a learning rate of $2\times10^{-4}$, 500 warm-up steps, and linear decay). The final checkpoint is evaluated at forced $R=d$ with the answer read at the last position.

\begin{table}[!ht]
\centering\small
\begin{tabular}{lrr}
\toprule
Reward recipe & $R=16$ mean (variance) & $R=32$ mean (variance)\\
\midrule
Joint CE + RL through $d=8$ & 87.73 (100.25) & 0.20 (0.04)\\
SFT $\to$ RL through $d=8$ & 85.07 (64.69) & 0.00 (0.00)\\
\bottomrule
\end{tabular}
\caption{\textbf{Answer persistence under further recurrence.} Accuracy (\%) on depth-16 queries, mean (variance), read at two budgets along one continuous rollout with the stop head bypassed.}
\label{tab:rl-final-persistence}
\end{table}

Table~\ref{tab:rl-final-persistence} shows that RL models reach high accuracy at $R=d=16$ ($85.07\%\text{--}87.73\%$) but fail to retain completed answers under continued recurrence at $R=32$ ($\le 0.20\%$). The main comparison uses the common forced budget $R=d$ for every looped model.

\section[Mechanistic Evidence]{Mechanistic Evidence\label{app:mechanistic-evidence}}
This appendix details the internal state-geometry visualizations, causal attention and readiness interventions, and multi-loop drift probes supporting Sections~\ref{sec:main-wait} and~\ref{sec:analysis}.
\subsection[Output-state geometry across composition depths]{Output-state geometry across composition depths\label{app:depth-state-geometry}}

\paragraph{Example test chain.}
The following depth-128 input repeats the relation cycle $(r_9,r_6,r_3)$ from root entity $e_{169}$. Its gold intermediate entities cycle through $e_{169}\to e_{417}\to e_{472}\to e_{169}$:
\begin{center}
\small
\setlength{\tabcolsep}{5pt}
\begin{tabular}{@{}l*{10}{c}@{}}
\toprule
Position $p$ & 0 & 1 & 2 & 3 & 4 & 5 & 6 & $\cdots$ & 127 & 128 \\
\midrule
Input token & \texttt{<e\_169>} & \texttt{<r\_9>} & \texttt{<r\_6>} & \texttt{<r\_3>} & \texttt{<r\_9>} & \texttt{<r\_6>} & \texttt{<r\_3>} & $\cdots$ & \texttt{<r\_9>} & \texttt{<r\_6>} \\
Gold entity & $e_{169}$ & $e_{417}$ & $e_{472}$ & $e_{169}$ & $e_{417}$ & $e_{472}$ & $e_{169}$ & $\cdots$ & $e_{417}$ & $e_{472}$ \\
\bottomrule
\end{tabular}
\end{center}

\begin{figure}[!t]
\centering
\includegraphics[width=\linewidth]{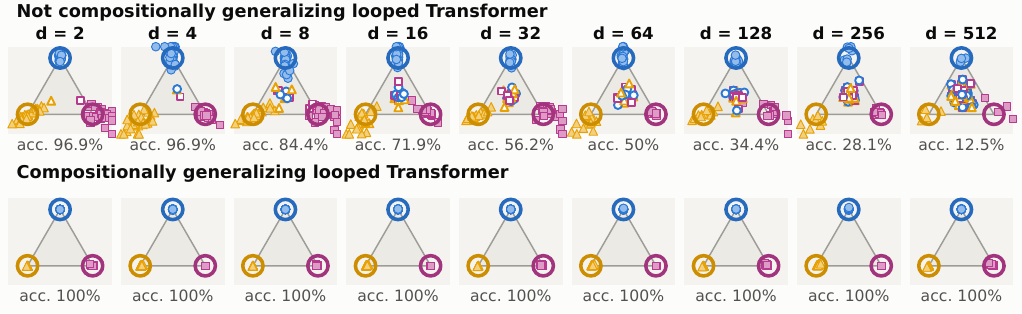}
\caption{\textbf{Front view of output states.} Face-on projections of Figure~\ref{fig:depth-state-geometry}. At 60k (top), more states project toward the triangle center as depth grows; at 200k (bottom), projections remain near their target embeddings. Off-plane distances are not visible in this view.}
\label{fig:depth-state-front}
\end{figure}

\begin{figure}[!t]
\centering
\includegraphics[width=\linewidth]{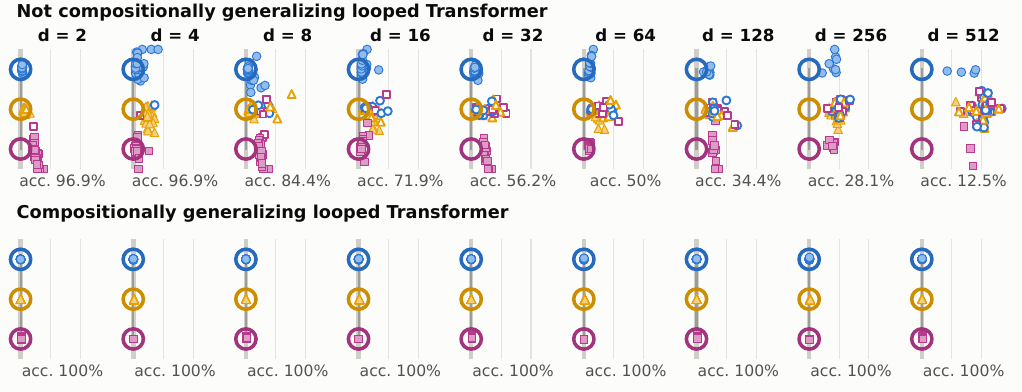}
\caption{\textbf{Side view of output states.} Horizontal displacement shows compressed distance from the entity-embedding plane; vertical position separates the three cycle entities. At 60k (top), states increasingly depart from the plane with depth; at 200k (bottom), they remain close to their target embeddings.}
\label{fig:depth-state-side}
\end{figure}

\begin{figure}[!t]
\centering
\includegraphics[width=\linewidth]{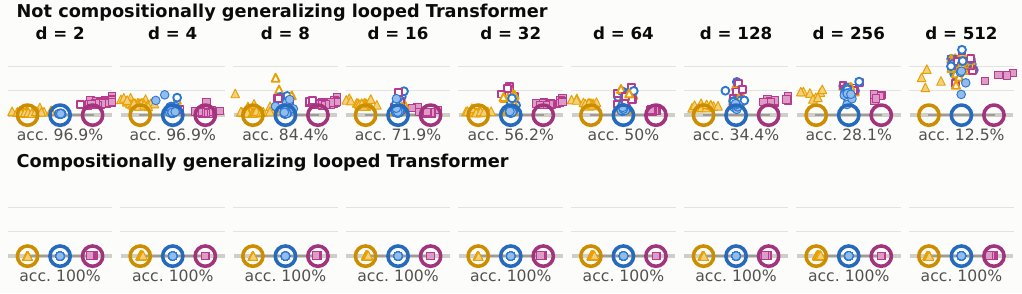}
\caption{\textbf{Top view of output states.} Horizontal position shows one in-plane coordinate; height shows compressed distance from the plane. The 60k states (top) move farther off-plane at greater depths, whereas the 200k states (bottom) remain close to the entity embeddings.}
\label{fig:depth-state-top}
\end{figure}

Figure~\ref{fig:depth-state-geometry} uses 32 disjoint three-cycle chains as a controlled visualization cohort, separate from the main mixed-distribution benchmark. Each cycle's entity-embedding plane is mapped to a common equilateral triangle. At $R=d$, we plot positions $d-2,d-1,d$ (96 states per card; the root is included at $d=2$). Color identifies the expected entity; filled markers select it as the nearest of 520 token embeddings, whereas the printed answer accuracies use the LM head. The third coordinate summarizes the unsigned residual norm outside the plane, drawn approximately $10\times$ smaller than in-plane distances. Grey dots mark projections; projections outside a card are placed at its edge (at most $11.46\%$, all at 60k). Figures~\ref{fig:depth-state-front}--\ref{fig:depth-state-top} show the same states from three orthographic views, with the same colors and marker conventions.


\subsection{Local composition interventions}
\label{app:causal-execution}

Figure~\ref{fig:causal-execution} evaluates frozen Clean Wait-CS checkpoints on the probe set of Appendix~\ref{app:data-protocol} at each depth in $\{2,4,8,16,32,64,128\}$, with no evaluation prefix or added noise.

\paragraph{Decoded trajectories.}
For depth 128, we record the full-vocabulary argmax at every position and loop, including loop zero, without state replacement or teacher forcing. The displayed example shows a representative depth-128 \texttt{all\_seen} chain. The template labels positions $j\leq R$ by their correct intermediate entities and positions $j>R$ by their original relations. The dashed diagonal is this prescribed frontier. Early execution counts as a template mismatch; semantic agreement does not require stationary hidden vectors.

\paragraph{Attention support.}
The self-plus-predecessor and self-only attention masks apply across every block and loop from the original input embeddings through $R=d$, leaving all other model operations unchanged. Because four blocks per loop allow information to propagate up to four positions per loop, the local mask still permits multi-token interaction while confirming that self-plus-predecessor attention suffices for accurate execution across the probe cohort.

\paragraph{Operand replacement.}
At frontiers $p\in\{2,4,8,16,32,64,128\}$ in the same depth-128 probe chains, a canonical state contains correct entity embeddings before $p$ and original relations from $p$ onward. One unmodified loop is then applied. Replacing the predecessor entity tests target $\phi_{r_p}(x')$; replacing the frontier relation tests $\phi_{r'}(v_{p-1})$. Alternatives must change the true target. A third intervention changes entities at positions $0,\ldots,p-2$, preserves the local operand pair, and averages three fixed distant-context draws per chain. Accuracy uses the true relation table. Changed prefixes need not form a globally consistent chain: these are local internal-state interventions. Panel C averages over seven frontier positions; its first three bars measure one-loop operation accuracy, while the last measures end-task accuracy from an uninterrupted rollout.

\subsection{Decoding and next-step state reuse}
\label{app:state-reuse}
\label{app:decode-reuse}

The state-reuse and readiness diagnostics evaluate the diagnostic set of Appendix~\ref{app:data-protocol}; checkpoint labels indicate training updates.

For the canonical write--read test, let $F$ be one loop and $C_t$ the canonical state with correct entity embeddings through position $t$ and original relations thereafter. For $t\in\{4,12,\ldots,124\}$, the writer produces $f=F(C_t)_{t+1}$. We decode $f$ with the model's final LayerNorm and full-vocabulary LM head, then insert it at position $t+1$ of $C_{t+1}$ and apply one loop to test the correct entity at $t+2$. The gold control inserts the correct entity embedding instead. There are $300\times16=4{,}800$ events per checkpoint; reuse is conditional on correct decoding of $f$.

At 200k updates (Section~\ref{sec:local-execution}; Table~\ref{tab:ext-reuse}), all 4,800 outputs decode correctly ($100.00\%$) in each model, while CE-only has 2,085 next-step reuse failures ($56.56\%$ reuse) and Clean Wait-CS has none ($100.00\%$). Both gold controls succeed on all events ($100.00\%$).

\subsection{Paired writer and reader interventions}
\label{app:writer-reader}
\label{app:paired-interventions}

The paired writer--reader probe scans $t=1,\ldots,126$ and retains events with historical survival $\bigcap_{i=1}^{t}\{\operatorname{LM}(H_i^i)=v_i\}$: each position decoded correctly at its own execution loop. This does not require every earlier position to remain correct in the current state. At $p=t+1$, the natural writer gives $f_N=F(H^t)_p$ and the canonical writer gives $f_C=F(C_t)_p$. The natural reader is $H^{t+1}$ and the canonical reader is $C_{t+1}$; replacing position $p$ with either writer output and applying one loop yields four tests at $p+1$. In $NN,NC,CN,CC$, the first letter identifies the writer and the second the reader. Both writer outputs must decode correctly to enter the table.

\begin{table}[!ht]
\centering
\small
\setlength{\tabcolsep}{5pt}
\begin{tabular}{lrrrrr}
\toprule
Checkpoint & Eligible events & \shortstack{Writer rescue\\$NN\to CN$} & \shortstack{Reader rescue\\$NN\to NC$} & \shortstack{Gold/$N$\\failures} & \shortstack{Gold/$N$+relation\\failures} \\
\midrule
Clean Wait-CS 90k & 33,117 & 34/67 & 6/67 & 19 & 17 \\
Clean Wait-CS 120k & 34,885 & 19/45 & 0/45 & 3 & 2 \\
Root-only 200k & 4,634 & 43/300 & 251/300 & 257 & 0 \\
\bottomrule
\end{tabular}
\caption{Paired rescues among the same natural $NN$ failures. Gold-control failure counts use all eligible events.}
\label{tab:writer-reader}
\end{table}

Gold/$N$ replaces the predecessor with its correct embedding in the natural reader, while Gold/$N$\allowbreak+relation additionally restores the original relation embedding at $p+1$. In root-only, restoring the waiting relation rescues all 257 Gold/$N$ failures, isolating waiting-operand drift as the primary reader-side bottleneck, whereas intermediate Clean Wait-CS failures (90k--120k) arise predominantly on the writer side before vanishing by 200k.

\subsection{Readiness and reuse across positions}
\label{app:readiness}

After natural loop $t=32$, readiness interventions change one predecessor and apply one further loop. In the early-insertion test, position 33 receives its gold entity embedding and position 34 is read. In the revert test, position 32 is reset to its original relation embedding and position 33 is read. Readiness is decoded by nearest token embedding among the 500 entities and 20 relations.

\begin{table}[!ht]
\centering
\small
\begin{tabular}{lrrr}
\toprule
Clean Wait-CS 120k intervention & Read position & Unmodified (\%) & Edited (\%) \\
\midrule
Insert ready predecessor & 34 & 0.00 & 99.33 \\
Revert predecessor to relation & 33 & 96.00 & 0.00 \\
\bottomrule
\end{tabular}
\caption{Readiness responses after loop 32 (\% of diagnostic chains). Correct means the target entity for the read position.}
\label{tab:readiness}
\end{table}

Inserting a completed entity embedding triggers immediate execution on $99.33\%$ of chains while reverting to a relation token suppresses execution on every chain that executed correctly without the edit ($96.00\%\to 0\%$), confirming that local updates are gated by predecessor readiness.

\paragraph{Cross-position update directions.}
\label{app:cross-position}
We sample 300 entity--relation pairs, one per chain context, and place each fixed pair at predecessor/frontier positions $p-1,p$ for $p\in\{2,8,16,32,64,96,128\}$, with gold entity embeddings before $p-1$ and original relations after $p$. Averaging the cosine similarity between local updates $F(C)_p-C_p$ across the 300 operand pairs for Clean Wait-CS at 200k yields a mean of $0.9995$ (minimum $0.9987$) across all 42 off-diagonal position pairs, versus $0.153$ under cyclically mismatched operand pairs, confirming a nearly position-invariant local execution update.

\subsection{Training dynamics and state drift}
\label{app:checkpoint-mechanism}

Figure~\ref{fig:depth-grokking} tracks a Clean Wait-CS trajectory across all 23 recorded checkpoints: 1k, 2k, 5k, and every 10k through 200k.

Panel A uses a fixed 8,000-example depth-two training subset, 1,000 validation examples, and the training-monitor set of Appendix~\ref{app:data-protocol} at every greater depth. ``Sustained'' means all later recorded points reach at least 99\%.

Panels B and C show depth-128 results on the probe set of Appendix~\ref{app:data-protocol}, with no evaluation prefix or added noise. Natural trajectories run uninterrupted for 128 loops without gold-state insertion. A canonical control instead supplies correct entity embeddings at completed positions and original relations elsewhere, then executes one loop. This restores several roles simultaneously, rather than isolating waiting states. Frontier accuracy uses full-vocabulary argmax. Panel C displays positions $\{2,4,8,16,32,64,128\}$ separately.

Panel B averages cumulative relative displacement over the positions eligible for each role:
\[
 \frac{\|h_i^R-h_i^{\mathrm{ref}}\|_2}
 {\max\{\|h_i^{\mathrm{ref}}\|_2,\epsilon_{\mathrm{num}}\}}.
\]
Root and wait reference their original embeddings; hold references its own output at expected execution loop $R=i$. Roles follow the prescribed schedule, with empty roles omitted. Membership therefore changes with loop count, and there is no wait measurement at $R=128$ for a depth-128 chain. This statistic is neither squared error nor the CS loss.

Fixing waiting positions 65--128 over $R\leq64$ (constant role membership), the per-loop waiting-displacement growth slope drops from $0.0139$ at 120k to $0.0043$ at 130k ($3.2\times$ reduction) and $6.3\times10^{-5}$ at 200k, coinciding with the sharp transition to sustained depth-128 accuracy.

\subsubsection{Per-loop interface repair}
\label{app:interface-repair}

The state-restoration curve in Figure~\ref{fig:interface-repair} uses the diagnostic set of Appendix~\ref{app:data-protocol} at all 23 recorded checkpoints. Starting from the original input embeddings, we execute one shared loop and, after each loop $t=1,\ldots,127$, replace the just-executed position $t$ by its nearest entity embedding in raw Euclidean distance (among all 500 entities). We also reset every still-waiting position $i\geq t+1$ to its own original relation embedding. The next loop then reads these repaired states. The final answer is the full-vocabulary LM-head argmax after loop 128, before any further edit. The entity choice uses the model state, not the gold intermediate entity; the relation reset uses the given input. The projection onto the model's entity embeddings and its prescribed timing are supplied externally.

At 5k, this combined repair raises accuracy from $0\%$ to $94.33\%$; at 120k, from $84.67\%$ to $99.33\%$; and at 130k, from $99.67\%$ to $100\%$, showing that the local atomic operator is already accurate early in training once between-loop state drift is removed.

\subsubsection{Centering and concurrent representation changes}
\label{app:centered-drift}

Raw displacement can include a direction invisible to LayerNorm. Write $Pz=z-\operatorname{mean}(z)\mathbf{1}$ for centering across channels. In this pre-LN model, a tokenwise constant shift passes through the residual stream while leaving normalized inputs and final logits unchanged. We therefore also examine centered errors in a separate 300-chain probe at $t\in\{16,64,112\}$. The fresh error is $h_t^t-E(v_t)$. For the conditional hold residual, we replace only position $t$ of the natural state $H^t$ by its correct entity embedding, execute one loop, and subtract that embedding from the resulting state at $t$. Each norm is divided by $\|E(v_t)\|_2$ and averaged over chains and the three positions. These are distinct measurements from Panel B's cumulative displacement over changing role memberships.

\begin{table}[t]
\centering
\small
\begin{tabular}{rcccc}
\toprule
Checkpoint & Natural $d=128$ (\%) & Fresh centered & Hold centered & Reuse failures (\%) \\
\midrule
120k & 84.67 & 1.203 & 0.144 & 0.19 \\
130k & 99.67 & 0.846 & 0.016 & 0.00 \\
200k & 100.00 & 0.128 & 0.0014 & 0.00 \\
\bottomrule
\end{tabular}
\caption{Concurrent changes in the Clean Wait-CS run. Centered errors use the separate probe in Appendix~\ref{app:centered-drift}. Reuse failures come from a canonical writer--reader test: all 4,800 fresh states decode correctly at each listed checkpoint, but some fail when consumed by the next step.}
\label{tab:concurrent-representation}
\end{table}

The corresponding raw conditional hold residual falls from 0.146 to 0.017 between 120k and 130k; the centered reduction in Table~\ref{tab:concurrent-representation} shows that this change persists after removing the mean direction. The reuse test follows Appendix~\ref{app:state-reuse}; all gold-embedding predecessor controls succeed at the listed checkpoints, showing that hold-state stabilization and next-step reuse emerge together across the 120k--130k transition.

\subsubsection{Continued execution and internal hold updates}
\label{app:continued-execution}

The long-continuation probe (Appendix~\ref{app:data-protocol}) runs the natural system for 128 loops, and then continues all positions for 256 additional loops, reaching $R=384$. At the final transition, we average $\|P(h_i^{384}-h_i^{383})\|_2/s_E$ and $\sqrt{w}|\operatorname{mean}(h_i^{384}-h_i^{383})|/s_E$ over all 129 positions and all chains. Here $w=768$ is the hidden width and $s_E$ is the mean nearest-neighbor distance between centered entity embeddings at that checkpoint. At 140k these centered and mean step sizes are $4.59\times10^{-6}$ and $5.75\times10^{-3}$; at 200k they are $3.65\times10^{-6}$ and $1.02\times10^{-4}$. Terminal answer accuracy is $100\%$ at 140k, 170k, and 200k, compared with $86.67\%$ at 120k and $98.33\%$ at 130k. At the 140k, 170k, and 200k checkpoints, the mean centered step size fell below $6\times10^{-6}$ by the eighth extra loop and stayed below that level at every later sampled loop. All answers were correct at each of the nine sampled loops through $R=384$.

Small net hold updates can coexist with large internal updates. In a canonical state at $t=64$ on 300 chains, the mean MLP-update norms in blocks 0 and 3, divided by the held entity's embedding norm, are respectively 12.98 and 12.65 at 120k, 13.16 and 12.64 at 130k, and 10.36 and 10.93 at 200k. The corresponding complete-loop hold residuals are 0.115, 0.016, and 0.0014. Since the attention and MLP increments sum to the complete-loop update, preservation here involves cancellation among substantial sublayer updates.

\subsection{Role-specific preservation and answer retention}
\label{app:extended-roles}
\label{app:pure-wait}
\label{app:probe-definitions}

Table~\ref{tab:role-support} pairs depth-128 accuracy with a canonical waiting-state probe. Every role-constrained model uses the same full shallow anchor, normalization, and 200k endpoint. Canonical probes use 100 constructed states per depth: an entity prefix, an executing frontier relation, and waiting relations. All conditions have 100\% frontier accuracy on these clean inputs, while their preservation and natural long-chain accuracies differ.

\begin{table}[!ht]
\centering\small
\setlength{\tabcolsep}{4pt}
\begin{tabular}{lrr}
\toprule
CS / objective & Mixed accuracy (\%) & Wait displacement\\
\midrule
Root & 50.09 (3322.01) & 0.153 (0.003)\\
Root+hold & 0.26 (0.10) & 0.207 ($<$0.001)\\
Root+wait & 100.00 (0.00) & 0.0014 ($<$0.001)\\
Full & 100.00 (0.00) & 0.0015 ($<$0.001)\\
Clean Wait-CS & 100.00 ($<$0.01) & 0.0014 ($<$0.001)\\
CE only & 0.16 ($<$0.01) & 24.56 (21.33)\\
\bottomrule
\end{tabular}
\caption{\textbf{Depth-128 role comparisons.} Mean (sample variance). Waiting displacement is the relative $\ell_2$ distance from each constructed target, distinct from the symmetric squared residual used for CS. CE only removes both anchor and CS.}
\label{tab:role-support}
\label{tab:canonical-all}
\end{table}

The ten high-accuracy constrained models retain every correct depth-128 answer through loop 256 on the retention probes, testing answer retention on completed chains rather than new depth-256 queries. Every condition that constrains waiting states (\texttt{root+wait}, \texttt{full}, and Clean Wait-CS) reduces waiting displacement to $\approx 0.0014$ and reaches $100.00\%$ depth-128 accuracy, whereas omitting waiting-state preservation leaves displacement two orders of magnitude larger ($\ge 0.153$); Appendix~\ref{app:ext-tolerance} formalizes the exact read-tolerance threshold.

\subsection{Multistep recovery and state restoration}
\label{sec:empirical-attractors}

\subsubsection{Controlled recovery probe}
\label{app:recovery-probe}

In a constructed chain of depth $D$, the first $q_0$ completed positions contain independently sampled entity embeddings and the remaining positions contain relation embeddings. Let $S$ be this clean state and $X^0$ its optionally perturbed version. Waiting positions receive Gaussian noise with per-coordinate standard deviation $\sigma\|E(r)\|/\sqrt{w}$, where $w=768$ is the hidden width. After each model update, $\Pi_i$ replaces the prescribed frontier at position $i$ with a pre-sampled entity embedding:
\begin{equation}
 X^{j+1}=\Pi_{q_0+j+1}\!\left(F_\theta(X^j)\right),
 \qquad 0\le j<D-q_0.
 \label{eq:controlled-attractor-probe}
\end{equation}
Here $j$ counts completed updates. The replacements supply a state format and execution schedule, without correct relation-chain answers. On the nonempty waiting mask $\mathcal W_j=\{i\in\{1,\ldots,D\}:i>q_0+j+1\}$, which excludes the next prescribed frontier, we measure
\begin{equation}
 \bar\delta_j=\frac{1}{|\mathcal W_j|}\sum_{i\in\mathcal W_j}
 \frac{\|X_i^j-S_i\|_2^2}{\|X_i^j\|_2^2+\|S_i\|_2^2}.
 \label{eq:controlled-wait-residual}
\end{equation}
Empty-mask means are undefined and excluded; the measured positions change with the horizon. This residual includes both baseline drift and response to noise.

\begin{table}[t]
\centering
\small
\setlength{\tabcolsep}{5pt}
\begin{tabular}{llrrrr}
\toprule
World & Update & Clean, 1 step & Clean, 16 steps & $\sigma=0.1$, 1 step & $\sigma=0.1$, 16 steps\\
\midrule
Primary & 200k & $8.71\!\times\!10^{-7}$ & $1.41\!\times\!10^{-6}$ & $9.40\!\times\!10^{-5}$ & $8.40\!\times\!10^{-6}$\\
\bottomrule
\end{tabular}
\caption{\textbf{Controlled waiting-state recovery.} Clean Wait-CS in the primary world, constructed depth 32, initial prefix bin $q_0=0$--7. Values are normalized squared residuals under the prescribed frontier schedule.}
\label{tab:controlled-attraction}
\end{table}

The 200k primary-world checkpoint reduces the noisy residual by more than an order of magnitude over 16 controlled steps while keeping the clean residual near $10^{-6}$ (Table~\ref{tab:controlled-attraction}). Across training checkpoints and task variants, however, a small clean one-step residual does not by itself guarantee reliable multistep execution or prevent late-training drift regressions (Appendices~\ref{app:ext-problems}, \ref{app:ext-balance}, and~\ref{app:ext-labelfree}), motivating the perturbed, longer-context Denoising Wait-CS objective ($\sigma\le 0.1$, $D=128$; Appendix~\ref{app:cs-details}).

\subsubsection{State restoration}
\label{app:snap-diagnostic}

State restoration projects completed positions to their nearest entity embeddings after each loop and restores the root and waiting relations to their original embeddings. An external schedule specifies completed positions; the intervention uses the model states and embedding table without gold intermediate answers. The final answer is scored before the last projection.

Because full state restoration combines root stabilization, waiting-state restoration, and completed-state projection, it does not isolate any single role; Appendix~\ref{app:interface-repair} tracks the combined effect of resetting waiting relations and projecting only the newly written state across primary-world training checkpoints, and Appendix~\ref{app:ext-reuse} separates waiting-relation reset from newly computed entity projection across training objectives.

\begingroup
\section{Training-Signal Controls, Further Problems, and In-Context Tables}
\label{app:ext}

This appendix addresses two questions under $\le 2$-hop answer supervision: (i) how deep compositional extrapolation varies with weight sharing, shallow state anchors, and label-free constructed-state consistency, and (ii) whether the same three-term objective transfers across altered relation graphs, non-bijective 2D grid navigation, and dynamic in-context lookup tables. Unless stated otherwise, every run trains the four-block full-causal loop of Appendix~\ref{app:training-protocol} for 200k updates on answer labels of depth at most two and evaluates the final checkpoint under natural inference ($R=d$) without test-time projection or state resets. Test sets are listed in Appendix~\ref{app:data-protocol}.

\subsection{Which training signals are needed?}
\label{app:ext-ingredients}

Shallow anchors and CS specify the serial state layout (which positions wait and which hold completed values) without encoding the relation maps or intermediate answers beyond depth two. The executing frontier receives no CS target. Table~\ref{tab:ext-ingredients} tests whether prescribing this layout suffices on its own when all rows receive the exact same depth-$\le 2$ answer data:

\begin{itemize}
\item \textbf{Paired loop ablations} (matched initialization per seed). Starting from the full Clean Wait-CS recipe (answer CE, shallow anchors, Wait-CS, and 0--128 prefixes), each row removes CS (anchors only), anchors (Wait-CS only), or both.
\item \textbf{Chain-of-thought ($\le 2$-hop traces supervised).} A non-looped 4-layer Transformer (width 768, 12 heads) trained to generate every relation and intermediate entity on the same atomic and two-hop queries with 0--128 random entity prefixes outside the loss for 200k sample-equivalent updates ($4\times$ batch size of 256 atomic and 256 two-hop queries per step at a learning rate of $2\times 10^{-4}$ with linear decay, matching the loop recipe's 12.8M atomic and 12.8M two-hop queries). Under autonomous greedy decoding, accuracy reaches $100\%$ at $d=2$ and $0\%$ at all tested depths beyond two hops from 5k updates onward ($96.5\%\text{--}98.6\%$ of depth-3 first errors select a wrong relation and every rollout halts after two steps), even though invoking the same model externally one step at a time succeeds on $100\%$ of chains through $d=128$.
\item \textbf{No weight sharing.} An untied 32-layer Transformer grouped into eight four-layer step blocks (227M parameters), applying group $t$ at step $t$ (identity beyond step eight) under the same anchor, Full-CS, and prefix schedule, evaluated at step $d$ through depth 8.
\end{itemize}

\begin{table}[!ht]
\centering
\fontsize{8}{9.4}\selectfont
\setlength{\tabcolsep}{3pt}
\begin{tabular*}{\linewidth}{@{\extracolsep{\fill}}lcccc@{}}
\toprule
\textbf{(a)} Training & $d=2$ & 3 & 4 & 8\\
\midrule
Chain-of-thought, $\le 2$-hop traces & 100.00 (0.00) & 0.00 (0.00) & 0.00 (0.00) & 0.00 (0.00)\\
Loop + CE + prefix & 100.00 ($<$0.01) & 0.27 ($<$0.01) & 0.18 ($<$0.01) & 0.19 ($<$0.01)\\
Loop + CE + anchor + prefix, no CS & 99.95 (0.01) & 99.43 (0.96) & 98.84 (4.04) & 94.63 (73.08)\\
Loop + CE + Wait-CS + prefix, no anchor & 99.92 (0.02) & 97.73 (5.13) & 87.92 (97.11) & 20.28 (411.69)\\
Anchor + Full-CS + prefix, no weight sharing & 100.00 (0.00) & 0.00 (0.00) & 0.00 (0.00) & 0.00 (0.00)\\
Loop + CE + anchor + Wait-CS + prefix (ours) & 100.00 (0.00) & 100.00 (0.00) & 100.00 (0.00) & 100.00 ($<$0.01)\\
\bottomrule
\addlinespace[4pt]
\toprule
\textbf{(b)} Training & $d=16$ & 32 & 64 & 128\\
\midrule
Chain-of-thought, $\le 2$-hop traces & 0.00 (0.00) & 0.00 (0.00) & 0.00 (0.00) & 0.00 (0.00)\\
Loop + CE + prefix & 0.18 ($<$0.01) & 0.16 (0.01) & 0.19 ($<$0.01) & 0.19 ($<$0.01)\\
Loop + CE + anchor + prefix, no CS & 69.43 (712.75) & 42.19 (2618.99) & 34.43 (3159.93) & 15.59 (715.50)\\
Loop + CE + Wait-CS + prefix, no anchor & 0.20 ($<$0.01) & 0.15 ($<$0.01) & 0.15 ($<$0.01) & 0.15 (0.02)\\
Anchor + Full-CS + prefix, no weight sharing & n/a & n/a & n/a & n/a\\
Loop + CE + anchor + Wait-CS + prefix (ours) & 100.00 (0.00) & 100.00 (0.00) & 100.00 ($<$0.01) & 100.00 (0.00)\\
\bottomrule
\end{tabular*}
\caption{\textbf{Training-signal controls.} Accuracy (\%), reporting mean (variance). All rows use answer labels of depth at most two. Loop rows: 200k updates; chain-of-thought: 200k sample-equivalent updates (matched 25.6M answer queries). n/a: the untied control applies identity beyond its eighth step group and cannot execute more than eight steps by construction.}
\label{tab:ext-ingredients}
\end{table}

At depth 128, mean accuracy was $100.00\%$ for the full shared-loop recipe, $15.59\%$ without Wait-CS (variance $715.50$), and $0.15\%$ without shallow anchors. The $\le 2$-hop chain-of-thought model scored $0.00\%$ at depth 128. The untied Full-CS control scored $0.00\%$ at $d=3,4,8$.

\subsection{Cross-problem generalization}
\label{app:ext-problems}

All runs in Table~\ref{tab:ext-problems} optimize the exact same three loss terms (depth-$\le 2$ answer CE, shallow state anchors, and Wait-CS), adapting only which input positions wait and where intermediate results are written. We compare \textbf{Clean Wait-CS} ($\sigma=0$, clean synthetic states) against \textbf{Denoising Wait-CS} ($\sigma\le 0.1$, row-level Gaussian perturbations on constructed completed and waiting states with waiting positions trained to return to their clean embeddings; Appendix~\ref{app:cs-details}), targeting recovery from small multi-loop deviations that clean one-step invariance alone need not suppress (Appendix~\ref{sec:empirical-attractors}).

\paragraph{Task families.}
\emph{Fixed-world relation variants} keep $500$ entities and $20$ bijective relations while varying the training structure: an independently sampled supervision graph on the same atomic facts; an independently sampled relation world; and sparser two-hop supervision with $k=4$ trained successors per relation instead of $8$ ($80$ supervised pairs, i.e., $40{,}000$ two-hop questions, with test splits defined relative to each graph's training pairs). \emph{Non-bijective 2D grid navigation} defines entities as the $500$ free cells of a $24\times 25$ grid containing $100$ walls, and relations as $20$ directional moves of one cell (eight directions), two cells (eight directions), or three cells (four directions). Moves targeting a wall or out-of-bounds cell leave the agent in place, making the transition maps non-bijective: $25.56\%$ of the $10{,}000$ atomic transitions self-loop, each move's image spans $387\text{--}419$ cells with at most two preimages per cell, and none of the $400$ two-move compositions collapses to a single move, while keeping the primary world's supervision graph and test relation sequences.

\begin{table}[!ht]
\centering
\fontsize{8}{9.4}\selectfont
\setlength{\tabcolsep}{2pt}
\newcommand{\prmv}[2]{#1\,{\fontsize{6}{7}\selectfont\color{black!55}(#2)}}
\begin{tabular*}{\linewidth}{@{\extracolsep{\fill}}llrrr@{}}
\toprule
Problem & CS variant & Overall (\%) & $d=32$ (\%) & $d=128$ (\%)\\
\midrule
\multicolumn{5}{@{}l}{\textit{Fixed-world relation variants}}\\
Primary world ($k=8$ successors) & Clean & \prmv{100.00}{$<$0.01} & \prmv{99.99}{$<$0.01} & \prmv{100.00}{$<$0.01}\\
Alternative supervision graph ($k=8$) & Clean & \prmv{100.00}{$<$0.01} & \prmv{100.00}{0.00} & \prmv{100.00}{0.00}\\
New relation world ($k=8$) & Clean & \prmv{100.00}{$<$0.01} & \prmv{100.00}{$<$0.01} & \prmv{100.00}{0.00}\\
4 trained successors ($k=4$, 80 pairs) & Clean & \prmv{99.79}{0.11} & \prmv{99.98}{$<$0.01} & \prmv{98.40}{7.50}\\
Primary world ($k=8$ successors) & Denoising & \prmv{100.00}{$<$0.01} & \prmv{100.00}{0.00} & \prmv{100.00}{0.00}\\
Alternative supervision graph ($k=8$) & Denoising & \prmv{99.99}{$<$0.01} & \prmv{99.99}{$<$0.01} & \prmv{100.00}{$<$0.01}\\
New relation world ($k=8$) & Denoising & \prmv{100.00}{$<$0.01} & \prmv{100.00}{$<$0.01} & \prmv{100.00}{$<$0.01}\\
4 trained successors ($k=4$, 80 pairs) & Denoising & \prmv{100.00}{$<$0.01} & \prmv{100.00}{$<$0.01} & \prmv{100.00}{$<$0.01}\\
\midrule
\multicolumn{5}{@{}l}{\textit{Non-bijective 2D grid navigation}}\\
Grid navigation ($24\times 25$, 100 walls) & Clean & \prmv{88.17}{136.91} & \prmv{100.00}{$<$0.01} & \prmv{35.17}{2951.42}\\
Grid navigation ($24\times 25$, 100 walls) & Denoising & \prmv{100.00}{0.00} & \prmv{100.00}{0.00} & \prmv{100.00}{0.00}\\
\bottomrule
\end{tabular*}
\caption{\textbf{Cross-problem transfer under a fixed three-term loss.} Accuracy (\%) reported as mean (variance) overall ($d=2,\ldots,128$) and at $d=32, 128$ (matching Table~\ref{tab:cross-problem}a). 200k updates, natural inference ($R=d$).}
\label{tab:ext-problems}
\end{table}

Across all fixed-world graph, world, and sparsity shifts, Clean Wait-CS transfers reliably through depth 128 ($98.40\%\text{--}100.00\%$ mean accuracy at $d=128$). On non-bijective grid navigation, Clean Wait-CS reaches $100.00\%$ at $d=32$ and hits $100\%$ on depth-128 monitoring mid-training, but suffers late-training waiting-state drift by 200k updates ($35.17\%$ at $d=128$; Appendix~\ref{app:ext-labelfree}). Denoising Wait-CS eliminates this late-training drift while achieving $100.00\%$ mean accuracy at $d=128$ on every bijective variant evaluated with this model and solving non-bijective navigation with $100\%$ accuracy at every depth in every seed.

\paragraph{Decoupling perturbation scale and constructed horizon.}
Because Denoising Wait-CS ($\sigma\le 0.1, D=128$) differs from Clean Wait-CS ($\sigma=0, D=32$) along both perturbation scale and constructed-chain depth while keeping the same $0\text{--}128$ shallow entity-prefix range ($131$ max training tokens; Appendix~\ref{app:cs-details}), Table~\ref{tab:ext-2x2} factorizes the $2\times 2$ design $\{D\in\{32,128\}\}\times\{\sigma\in\{0,\le 0.1\}\}$ across the primary world, non-bijective grid navigation, doubled relation vocabulary ($N_R=40$, $N_E=500$, $k=8$), and doubled entity vocabulary ($N_E=1{,}000$, $N_R=20$, $k=8$). The four corners reveal a clean double dissociation: extending the constructed horizon $D$ from $32$ to $128$ without noise lifts $N_E=1{,}000$ depth-128 accuracy from $0.06\%$ to $100.00\%$ yet leaves grid navigation ($43.45\%$) and $N_R=40$ ($28.12\%$) unstable; conversely, adding $\sigma\le 0.1$ denoising at $D=32$ lifts grid navigation from $35.17\%$ to $99.68\%$ and improves $N_R=40$ from $7.48\%$ to $67.21\%$ but leaves $N_E=1{,}000$ at chance ($0.12\%$). Pairing both changes in Denoising Wait-CS ($D=128, \sigma\le 0.1$) is the only corner that solves all four stress tests near $100\%$.

\begin{table}[!ht]
\centering
\fontsize{8}{9.4}\selectfont
\setlength{\tabcolsep}{2pt}
\newcommand{\fv}[2]{#1\,{\fontsize{6}{7}\selectfont\color{black!55}(#2)}}
\begin{tabular*}{\linewidth}{@{\extracolsep{\fill}}lrrrr@{}}
\toprule
Wait-CS variant ($D, \sigma$) & Primary ($d=128$) & Grid nav.\ ($d=128$) & $N_R=40$ ($d=128$) & $N_E=1{,}000$ ($d=128$)\\
\midrule
Clean Wait-CS ($D=32, \sigma=0$) & \fv{100.00}{$<$0.01} & \fv{35.17}{2951.42} & \fv{7.48}{82.21} & \fv{0.06}{$<$0.01}\\
Long-CS only ($D=128, \sigma=0$) & \fv{100.00}{0.00} & \fv{43.45}{2411.69} & \fv{28.12}{1048.74} & \fv{100.00}{0.00}\\
Noise only ($D=32, \sigma\le 0.1$) & \fv{100.00}{0.00} & \fv{99.68}{0.29} & \fv{67.21}{3224.68} & \fv{0.12}{0.01}\\
Denoising Wait-CS ($D=128, \sigma\le 0.1$) & \fv{100.00}{0.00} & \fv{100.00}{0.00} & \fv{100.00}{0.00} & \fv{100.00}{0.00}\\
\bottomrule
\end{tabular*}
\caption{\textbf{$2\times 2$ factorization of constructed horizon $D$ and perturbation scale $\sigma$.} Accuracy (\%), reported as across-seed mean (unbiased variance) at 200k updates under natural inference ($R=d$). All four regimes share identical $0\text{--}128$ shallow entity prefixes ($131$ max training tokens). $N_R=40$ and $N_E=1{,}000$ keep $k=8$.}
\label{tab:ext-2x2}
\end{table}

\subsection{Dynamic in-context tables}
\label{app:ext-incontext}

Whereas the fixed-world tasks store relations in model weights, the dynamic in-context task supplies a fresh random permutation $\pi$ of $L$ entities in each prompt as $L$ unordered key--value pairs $K(a_1)\,\pi(a_1)\,\ldots\,K(a_L)\,\pi(a_L)$ (using dedicated key tokens $K(a)$), followed by a separator, a start entity $x$, and $d$ identical hop tokens whose target answer is $\pi^d(x)$. Answer CE is supervised solely at one and two hops ($64$ rows each per update) with unchanged loss code, treating hop tokens as the waiting and executing operations; during training, $0\text{--}128$ random entity tokens are inserted between the separator and $x$, table and separator tokens are anchored to their input embeddings, and each synthetic CS sequence draws a fresh table, separator, start entity, and hop chain ($L=8, 12$ train for 200k updates; $L=16$ trains for 400k updates with linear decay to zero). Because returning $x$ unchanged succeeds whenever $x$'s cycle length divides $d$ (occurring with probability $1/L$ at prime $d=127$ versus $4/8$, $4/12$, and $5/16$ at $d=128$ for $L=8, 12, 16$), depth $127$ provides the stricter non-divisibility test, while fresh per-row sampling ($\approx 3.1\times 10^7$ training tables for $L=8, 12$ and $6.3\times 10^7$ for $L=16$ against $8!=40{,}320$, $12!\approx 4.8\times 10^8$, and $16!\approx 2.1\times 10^{13}$) transitions from depth-only extrapolation at $L=8$ to genuinely unseen test permutations at $L=12$ ($\approx 94\%$ unseen) and $L=16$ ($>99.999\%$ unseen).

\begin{table}[!ht]
\centering
\fontsize{8}{9.4}\selectfont
\setlength{\tabcolsep}{1.8pt}
\newcommand{\icmv}[2]{#1\,{\fontsize{6}{7}\selectfont\color{black!55}(#2)}}
\begin{tabular*}{\linewidth}{@{\extracolsep{\fill}}lrrrrrrr@{}}
\toprule
Setting & $d=1$ & $d=2$ & $d=8$ & $d=32$ & $d=64$ & $d=127$ & $d=128$\\
\midrule
$L=8$, Clean (200k) & \icmv{100.00}{0.00} & \icmv{100.00}{0.00} & \icmv{100.00}{0.00} & \icmv{100.00}{0.00} & \icmv{15.57}{47.45} & \icmv{12.27}{2.82} & \icmv{12.43}{0.34}\\
$L=8$, Denoising (200k) & \icmv{100.00}{0.00} & \icmv{100.00}{0.00} & \icmv{100.00}{0.00} & \icmv{99.53}{0.65} & \icmv{99.50}{0.75} & \icmv{98.27}{9.01} & \icmv{98.53}{6.45}\\
$L=12$, Denoising (200k) & \icmv{100.00}{0.00} & \icmv{100.00}{0.00} & \icmv{100.00}{0.00} & \icmv{100.00}{0.00} & \icmv{99.60}{0.48} & \icmv{99.50}{0.61} & \icmv{99.23}{1.16}\\
$L=16$, Denoising (400k) & \icmv{100.00}{0.00} & \icmv{100.00}{0.00} & \icmv{100.00}{0.00} & \icmv{100.00}{0.00} & \icmv{100.00}{0.00} & \icmv{99.53}{0.65} & \icmv{99.37}{1.20}\\
\bottomrule
\end{tabular*}
\caption{\textbf{Dynamic in-context permutation lookup across depths.} Accuracy (\%), reporting mean (variance) on newly sampled $L$-row tables at natural inference ($R=d$; chance $1/L$; matching Table~\ref{tab:cross-problem}b). Answer supervision is restricted to $d\le 2$.}
\label{tab:ext-incontext}
\end{table}

Clean Wait-CS solves $8$-row in-context lookup cleanly through $d=32$ ($100.00\%$ across seeds) before collapsing near the $1/8$ chance level at $d=64\text{--}128$ ($12.27\%$ at $d=127$ and $12.43\%$ at $d=128$; Table~\ref{tab:ext-incontext}). Denoising Wait-CS sustains compositional lookup through depths $127$ and $128$ across all three table sizes, reaching $98.27\%\text{--}99.53\%$ mean accuracy at $d=127$ and $98.53\%\text{--}99.37\%$ at $d=128$. After 200k updates on 16-row tables, the seed-1 diagnostic run answered only $43.5\%$ of one-hop queries correctly and performed near chance at depth 128 ($6.2\%$). At 400k updates, the corresponding mean accuracies were $100.00\%$ and $99.37\%$.

\subsection{Scope of these results}
\label{app:ext-scope}

Although Wait-CS requires no answer labels beyond depth two, applying it requires specifying the serial state-role layout (which positions wait and where intermediate outputs are written), making direct application to tasks with unknown latent schedules nontrivial. Within that serial one-hop-per-loop regime, the learned operator prioritizes horizon generalization over asymptotic step efficiency (executing $d$ loops rather than discovering $O(\log d)$ pointer doubling), with cross-problem and in-context evaluations tested up to depth $128$ and $16$-row tables.
\endgroup

\begingroup
\section{Write--Read Interface, Ported Baselines, and Label-Free Diagnostics}
\label{app:ext-2}

This appendix presents the causal state interventions, baseline diagnostics, and quantitative read-tolerance measurements supporting Section~\ref{sec:analysis} and the long-chain evaluations of Section~\ref{sec:experiments}. Appendices~\ref{app:ext-reuse}--\ref{app:ext-balance} isolate single-step state usability from multi-loop waiting drift across individual loss components and post-loop realignment rules, while Appendices~\ref{app:ext-ports}--\ref{app:ext-cost} analyze shallow generalization splits and recurrence budgets for ported objectives, label-free collapse detection, and computational cost. Finally, Appendix~\ref{app:ext-tolerance} formalizes the read-tolerance gate ($\rho_{\mathrm{wait}}, \rho_{\mathrm{write}} < 1$), evaluating all diagnostics under $\le 2$-hop answer supervision and natural inference ($R=d$) on the diagnostic set of Appendix~\ref{app:data-protocol} unless noted otherwise.

\subsection{One-step reuse and long-chain execution}
\label{app:ext-reuse}

Because the two-model write--read test in Section~\ref{sec:local-execution} (Appendix~\ref{app:state-reuse}) compares CE-only directly against the complete recipe, we isolate each added training signal individually on the same canonical write--read test and evaluate depth-128 chains under two analysis-only between-loop interventions (Table~\ref{tab:ext-reuse}): \emph{Reset} restores every unexecuted waiting relation to its input embedding, and \emph{Projection} replaces only the newly written state with its nearest entity embedding without consulting gold answers (all formal evaluations elsewhere use natural rollouts without between-loop interventions; Appendix~\ref{app:standard-loop-details}).

\begin{table}[!ht]
\centering\small
\setlength{\tabcolsep}{5pt}
\begin{tabular}{lrrrrr}
\toprule
Training & Next-step reuse (\%) & Natural & Reset only & Projection only & Both\\
\midrule
CE only (Appendix~\ref{app:state-reuse}) & 56.56 & 0.67 & 0.33 & 0.67 & 99.33\\
Wait-CS only & 99.94 & 0.33 & 0.00 & 0.00 & 78.33\\
Anchors only & 100.00 & 1.00 & 100.00 & 0.00 & 100.00\\
Clean Wait-CS (120k) & 99.81 & 84.67 & 85.67 & 99.33 & 99.33\\
Clean Wait-CS (200k) & 100.00 & 100.00 & 100.00 & 100.00 & 100.00\\
\bottomrule
\end{tabular}
\caption{\textbf{Single-step state reuse versus long-chain error loci.} Next-step reuse (\%) on the canonical write--read test of Appendix~\ref{app:state-reuse} for single-seed diagnostic checkpoints (all states decode at $100.00\%$, as do gold-embedding controls), alongside depth-128 accuracy (\%) under natural execution, waiting-relation reset, newly computed entity projection, or both applied after every loop. On full depth-128 evaluations, the probed Wait-CS-only and Anchors-only checkpoints score $0.21\%$ and $0.20\%$, respectively (compare the anchor-only cohort in Table~\ref{tab:main-depth} [$0.09\%$] and the paired-initialization cohort in Table~\ref{tab:signal-necessity} [$15.59\%$, variance $715.50$]).}
\label{tab:ext-reuse}
\end{table}

Table~\ref{tab:ext-reuse} establishes two core findings. First, adding either shallow anchors alone ($100.00\%$) or Wait-CS alone ($99.94\%$; $100.00\%$ in the paired ablation cohort) fully or nearly fully repairs single-step continuous handoff relative to CE-only ($56.56\%$), yet both single-ingredient diagnostic checkpoints remain at chance on full depth-128 evaluations ($0.20\%$ and $0.21\%$; compare the anchor-only cohort in Table~\ref{tab:main-depth} [$0.09\%$] and the paired-initialization cohort in Table~\ref{tab:signal-necessity} [$15.59\%$, variance $715.50$]), refuting independent step-error compounding ($\ge 92\%$ and $\ge 81\%$ at one-sided 95\% Clopper--Pearson bounds over $127$ steps). Second, between-loop edits separate distinct failure loci: on Anchors only, Reset alone recovers $100\%$ of chains while Projection recovers $0\%$, isolating the error to unexecuted waiting relations; conversely, at 120k updates of Clean Wait-CS, Projection alone lifts accuracy from $84.67\%$ to $99.33\%$ (Reset alone: $85.67\%$), placing the residual error, before delayed generalization emerges, primarily in freshly written entities.

\subsection{Realigning written states}
\label{app:ext-realign}

DiscoLoop realigns a newly written bridge state with the embedding of its decoded token \citep{fu2026discoloop}. We apply this realignment after every loop on our checkpoints, replacing each newly written state $h$ with $(1-\alpha)h+\alpha E(b)$ for decoded token $b$, $\alpha\in\{0.1,0.25,0.5,0.75,1\}$, and raw or norm-matched embedding $E$; Table~\ref{tab:ext-realign} reports the best of these ten settings evaluated directly on the test chains, giving realignment an upper-bound advantage.

\begin{table}[!ht]
\centering\small
\begin{tabular}{lrrr}
\toprule
Model & Natural & Realignment & Realignment + reset\\
\midrule
CE only & 0.00--0.67 & 0.00--0.67 & 99.33--99.67\\
Anchors only & 1.00 & 0.00--0.67 & 100.00\\
Clean Wait-CS (5k) & 0.00 & 0.00 & 98.00\\
Clean Wait-CS (60k) & 12.00 & 86.33 & 87.67\\
Clean Wait-CS (120k) & 84.67 & 99.33 & 99.33\\
\bottomrule
\end{tabular}
\caption{\textbf{Post-loop output realignment over long chains.} Depth-128 accuracy (\%) (ranges across evaluated checkpoints; best of ten $\alpha$ and norm-matching settings per checkpoint). Reset restores unexecuted waiting relations after every loop.}
\label{tab:ext-realign}
\end{table}

On CE-only and Anchor-only models, realignment alone yields at most $0.67\%$ depth-128 accuracy ($\le 1.3\%$ at any $d\ge 3$ on CE-only loops and $\le 0.7\%$ at $d\in[64,128]$ on Anchor-only loops), whereas pairing realignment with waiting-relation reset recovers $99.33\text{--}100\%$. Output realignment substantially repairs long chains on its own only at intermediate Clean Wait-CS checkpoints (60k and 120k), where Wait-CS has already stabilized unexecuted waiting relations.

We also evaluate a direct port of the DiscoLoop architecture, inserting a discrete embedding channel at every position and loop ($\alpha=1, \tau=1, K=2$) without positional encodings or prefixes under matched $\le 2$-hop answer supervision and the optimization protocol of Appendix~\ref{app:ext-ports}. The port achieves $100.00\%$ ($0.00$) on atomic facts and training pairs and $84.16\%$ ($1.38$) on held-out $d=2$ pairs, but scores at most $0.31\%$ across fixed recurrence budgets $R=1,\ldots,256$ for all $d\ge 3$ (chance $0.20\%$), consistent with two-hop output realignment leaving multi-loop waiting drift unaddressed.

\subsection{Write error and waiting-state drift over training}
\label{app:ext-balance}

Table~\ref{tab:ext-balance} tracks two diagnostics across a dense-checkpoint Clean Wait-CS run (distinct from the single diagnostic checkpoints in Tables~\ref{tab:concurrent-representation}, \ref{tab:ext-reuse}, and~\ref{tab:ext-realign}): (i) the one-loop entity output error from clean canonical inputs, measured in units of half the Euclidean margin from the target entity embedding to its nearest competing entity embedding (median across chains, maximized over positions $2, 8, 32, 64, 128$; even at $4.85$, $99.67\text{--}100\%$ of states decode to the right entity), and (ii) the 16-loop controlled waiting residual $\bar\delta_{16}$ of Equation~\eqref{eq:controlled-wait-residual} ($256$ synthetic chains) normalized by the initial expected squared residual $\bar\delta_0 = \sigma^2/(2+\sigma^2) \approx 0.0050$ at $\sigma=0.1$.

\begin{table}[!ht]
\centering\small
\setlength{\tabcolsep}{4pt}
\begin{tabular}{lrrrrrrrrr}
\toprule
Updates & 20k & 60k & 100k & 110k & 120k & 130k & 140k & 150k & 200k\\
\midrule
Output error of a new state & 4.85 & 3.33 & 2.36 & 2.05 & 1.60 & 1.36 & 1.13 & 0.78 & 0.24\\
Waiting residual, 16 loops / noise & 181 & 42.5 & 38.5 & 0.56 & 2.83 & 3.10 & 0.48 & 0.29 & 0.0017\\
Depth-128 accuracy (\%) & 0.00 & 7.67 & 70.67 & 73.67 & 84.33 & 94.33 & 99.67 & 100.00 & 100.00\\
\bottomrule
\end{tabular}
\caption{\textbf{Write error and waiting-state residual over training.} Dense checkpoints of Clean Wait-CS; residuals use $256$ controlled synthetic chains.}
\label{tab:ext-balance}
\end{table}

As natural depth-128 accuracy rises from $0\%$ at 20k updates to $100\%$ from 150k onward, one-loop entity output error falls monotonically from $4.85$ to $0.24$ and the 16-loop waiting residual drops by five orders of magnitude from $181$ to $0.0017$. Three structural asymmetries in Equations~\eqref{eq:anchor} and~\eqref{eq:cs} explain why waiting preservation stabilizes first while exact Euclidean entity writing lags behind. First, preserving a waiting token aligns with the residual skip connection over only $N_R=20$ relation embeddings and receives dense per-position targets from Equation~\eqref{eq:cs} once Wait-CS begins at 20k, whereas frontier writing must map $N_E\times N_R=10{,}000$ operand pairs to exact embedding coordinates with no CS supervision at the executing position. Second, because Pre-LN answer cross-entropy leaves output norm and uniform shift unconstrained once one-step argmax saturates, Euclidean write alignment relies on Equation~\eqref{eq:anchor}, where the $1\text{--}2$ executing positions are heavily diluted by $0\text{--}128$ anchored prefix tokens across four loops. Third, because execution and preservation share the same recurrent blocks, off-manifold frontier writes perturb the large attention--MLP cancellation that sustains downstream preservation along uninterrupted rollouts (Appendix~\ref{app:continued-execution}) until late anchor refinement and learning-rate decay tighten both channels. Appendix~\ref{app:ext-tolerance} measures waiting drift and write error along natural rollouts relative to the read tolerance of the corresponding next-loop reader.

\subsection{Ported published objectives}
\label{app:ext-ports}

The published recurrent-depth baselines in Table~\ref{tab:main-depth} are ports trained for 200k sample-equivalent updates ($4\times$ batch size of $512$ shallow queries per step at a learning rate of $2\times 10^{-4}$, matching the $25.6\text{M}$ shallow answer queries processed over 200k updates by Wait-CS). Table~\ref{tab:ext-ports} decomposes their shallow accuracy across atomic facts, training two-hop pairs (every tenth of the $80{,}000$ training pairs), and held-out $d=2$ pairs (\texttt{one\_new}).

\begin{table}[!ht]
\centering\small
\begin{tabular}{lrrr}
\toprule
Port & Atomic facts & Training pairs & Held-out pairs, $d=2$\\
\midrule
Recall + progressive loss & 99.84 (0.05) & 99.92 ($<$0.01) & 77.32 (4.39)\\
NDR & 100.00 (0.00) & 100.00 (0.00) & 84.91 (0.73)\\
Input injection & 100.00 (0.00) & 100.00 (0.00) & 85.89 (18.35)\\
Dynamic recurrence & 100.00 (0.00) & 100.00 (0.00) & 81.43 (24.84)\\
FPR mixing & 100.00 (0.00) & 100.00 (0.00) & 89.92 (0.33)\\
Clean Wait-CS (ours) & 100.00 (0.00) & 100.00 (0.00) & 100.00 (0.00)\\
\bottomrule
\end{tabular}
\caption{\textbf{Shallow generalization split of ported recurrent objectives.} Accuracy (\%), reporting across-seed mean (variance) after 200k sample-equivalent updates (three seeds per port).}
\label{tab:ext-ports}
\end{table}

All five ports fit atomic facts and training pairs ($99.84\%\text{--}100.00\%$) and already lose $10\text{--}23$ points on held-out $d=2$ adjacencies ($77.32\%\text{--}89.92\%$) before depth extrapolation begins. Sweeping every fixed recurrence budget $R=1,\ldots,256$ improves pooled accuracy over $R=d$ by $\ge 10$ points in only one cell (Recall + progressive loss at $d=3$: $19.62\%$ at $R=208$ vs.\ $0.20\%$ at $R=d$); from $d\ge 8$ onward, the best fixed budget gives at most $0.38\%$ across Recall, NDR, Input injection, and Dynamic recurrence, while FPR mixing peaks at $R=d$ through $d=32$ and stays $\le 0.11\%$ beyond. Post-hoc KL/entropy halting criteria likewise yield at most $3.33\%$ at $d=3$ and $\le 0.53\%$ for $d\ge 4$.

\subsection{A label-free failure detector}
\label{app:ext-labelfree}

Let $\Delta_{127}$ denote the relative displacement of the final waiting relation (position 128) from its input embedding after 127 natural loops, averaged over the diagnostic set without using answer labels. Selected from $15$ candidate label-free metrics with its threshold $\Delta_{127}\le 0.9$ fit on $75$ primary-world checkpoints and frozen, $\Delta_{127}$ classifies $26/26$ clearly succeeding ($\ge 90\%$ depth-128 accuracy, $20$ checkpoints) or clearly failing ($\le 10\%$, $6$ checkpoints) out-of-sample checkpoints drawn from $23$ subsequent fixed-world and task-variant runs at 100k and 200k updates (Table~\ref{tab:ext-labelfree}; the remaining $20$ checkpoints fall in the intermediate transition band).

\begin{table}[!ht]
\centering\small
\begin{tabular}{lr}
\toprule
Diagnostic & Out-of-sample\\
\midrule
$\Delta_{127}\le0.9$ predicts success & 26/26\\
Recovery probe of Appendix~\ref{app:recovery-probe}, clean, 1 step & 25/26\\
Same, noisy, 16 steps & 26/26\\
Depth-2 accuracy & 25/26\\
\bottomrule
\end{tabular}
\caption{\textbf{Checkpoint diagnostics.} Correct classifications on the $26$ clearly succeeding or failing out-of-sample checkpoints.}
\label{tab:ext-labelfree}
\end{table}

Along Clean Wait-CS grid-navigation training trajectories, $\Delta_{127} > 0.9$ flags $12$ of $14$ consecutive good-to-bad drift transitions, serving as a label-free collapse detector rather than a standalone checkpoint-selection rule.

\subsection{Computational cost}
\label{app:ext-cost}

On a single H100 GPU, 200k-update training takes $6.9$ hours for Clean Wait-CS and $6.6\text{--}7.4$ hours for Denoising Wait-CS, compared with $13\text{--}24$ minutes for shallow-only ported recurrent objectives that process no label-free CS batches. At depth $2{,}048$ ($2{,}048$ loops over $2{,}049$ tokens at batch size 5), dense full-causal inference takes $22.4$ seconds per chain on one H100 ($\approx 2.5$ GPU-hours for $400$ chains), while evaluating the label-free $\Delta_{127}$ diagnostic over $300$ depth-128 inputs takes approximately two minutes per checkpoint.

\subsection{Write error relative to read tolerance}
\label{app:ext-tolerance}

Each loop reads continuous states written or preserved by earlier loops. Figures~\ref{fig:ext-read}--\ref{fig:ext-training} compare single-loop write error against next-loop read tolerance on the diagnostic set across non-generalizing CE-only checkpoints (six checkpoints at 100k and 200k updates; $0\text{--}0.7\%$ depth-128 accuracy) and generalizing Clean Wait-CS checkpoints (three 200k checkpoints at $100\%$ depth-128 accuracy, corroborated on mid-training 100k checkpoints and Denoising Wait-CS checkpoints at 100k and 200k updates), alongside dense 10k-interval training trajectories from 10k to 200k updates for CE-only, Clean Wait-CS, and Denoising Wait-CS runs.

\emph{Distance ratio.} The distance ratio of a hidden state is its Euclidean distance to the target token embedding divided by its distance to the nearest competing embedding of the same vocabulary table (entities or relations), evaluated after the first block's layer normalization; values below $1$ decode to the correct token, with $1$ marking the nearest-neighbor decision boundary.

\emph{Read tolerance.} Starting from clean canonical states at loop $t\in\{2,10,\ldots,122\}$ (exact entity embeddings at positions $0,\ldots,t-1$ and input relation embeddings at $t,\ldots,d$), one input state is rotated toward its nearest competing table embedding by fraction $\lambda$ of the inter-embedding angle while preserving the mean and scale removed by layer normalization ($\lambda=0.5$ is the angular midpoint; $\lambda=1$ lands on the competing embedding). Running one loop measures whether the downstream readout fails for the \emph{frontier token} at position $t$ (\textsc{frontier} in Figure~\ref{fig:execution-states}) or the \emph{predecessor entity} at position $t-1$ (the last \textsc{hold} state); for a \emph{waiting token} (\textsc{wait}), position $t+4$ is rotated and evolved for four otherwise clean-reset loops before execution. Here $\lambda_{50}$ and $\tau_{50}$ denote the angular fraction and corresponding input distance ratio at which $50\%$ of readouts fail.

\emph{Write error relative to read tolerance.} Along natural rollouts ($R=d$), we divide two pre-read distance ratios at depth $t$ by the $\tau_{50}$ of the reader that consumes them: $\rho_{\mathrm{wait}}(t)$ divides the distance ratio of the waiting relation at position $t$ (just before loop $t$ executes it, after $t-1$ waiting loops) by the frontier token's $\tau_{50}$, and $\rho_{\mathrm{write}}(t)$ divides the distance ratio of the entity newly written at position $t$ by the predecessor entity's $\tau_{50}$. A value $\rho=1$ indicates that accumulated write or waiting error reaches the $50\%$ misread threshold.

\begin{figure}[!t]
\centering
\includegraphics[width=\linewidth]{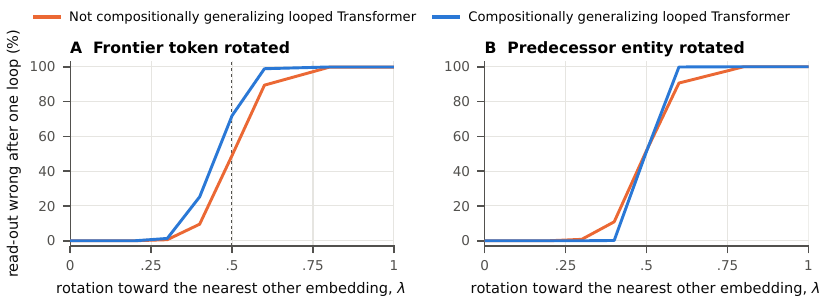}
\caption{\textbf{Single-loop read tolerance.} Misread rate after one loop from clean canonical states when rotating a single input by angular fraction $\lambda$ toward its nearest competing embedding (dashed line: $\lambda=0.5$). \textbf{A:} Frontier relation token. \textbf{B:} Predecessor entity token. Orange: non-generalizing CE-only checkpoints ($0\text{--}0.7\%$ at $d=128$). Blue: generalizing Clean Wait-CS checkpoints ($100\%$ at $d=128$). Curves show checkpoint means.}
\label{fig:ext-read}
\end{figure}

\begin{figure}[!t]
\centering
\includegraphics[width=\linewidth]{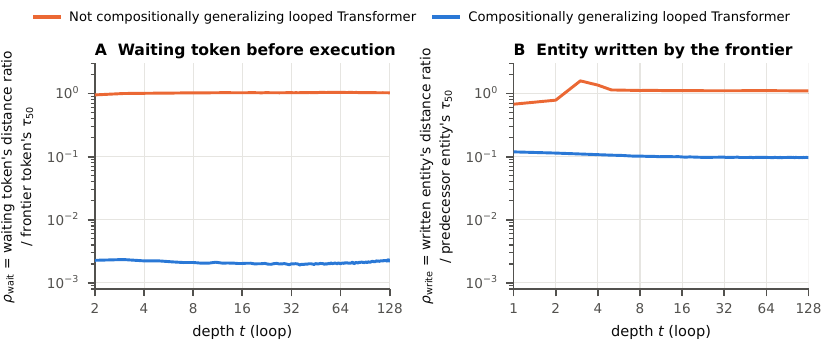}
\caption{\textbf{Write error relative to read tolerance across depth.} Natural execution ($R=d$) on depth-128 chains (log scale; cohorts as in Figure~\ref{fig:ext-read}). \textbf{A:} Normalized waiting-relation drift $\rho_{\mathrm{wait}}$ immediately prior to execution. \textbf{B:} Normalized frontier entity write error $\rho_{\mathrm{write}}$. Dashed line: read-tolerance boundary $\rho=1$ (medians over chains, then checkpoints; non-generalizing rollouts fail on every chain from loop 3 onward).}
\label{fig:ext-depth}
\end{figure}

\begin{figure}[!t]
\centering
\includegraphics[width=0.85\linewidth]{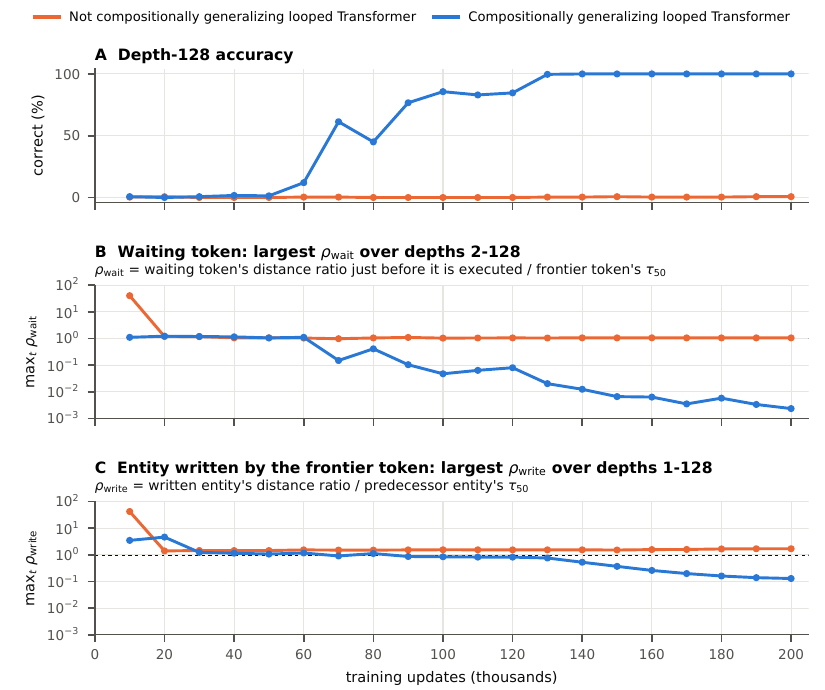}
\caption{\textbf{Write error relative to read tolerance across training.} The CE-only (orange, non-generalizing) and Clean Wait-CS (blue, generalizing) runs both used seed 7 and were evaluated every 10k updates. \textbf{A:} Natural depth-128 accuracy. \textbf{B, C:} Worst-case normalized waiting drift $\max_t \rho_{\mathrm{wait}}$ ($t\in[2,128]$) and entity write error $\max_t \rho_{\mathrm{write}}$ ($t\in[1,128]$), taking medians across chains (log scale; dashed line: $\rho=1$; at 10k updates CE-only has not yet fit single-hop reads).}
\label{fig:ext-training}
\end{figure}

\paragraph{Generalizing and non-generalizing loops share essentially the same read tolerance.} Across all Clean Wait-CS, Denoising Wait-CS, and post-10k CE-only checkpoints, single-loop readers tolerate perturbations up to the angular midpoint: $\lambda_{50}\in[0.42,0.51]$ for the frontier relation and $\lambda_{50}\in[0.49,0.50]$ ($\tau_{50}\in[0.95,1.03]$) for the predecessor entity (Figure~\ref{fig:ext-read}), with waiting tokens tolerating $\lambda_{50}\in[0.39,0.52]$ in generalizing runs. Generalization thus stems from cleaner writes and preservation rather than a more forgiving reader.

\paragraph{Only the generalizing cohort keeps both error ratios below $1$ across all measured depths.} In generalizing Clean Wait-CS runs, chain-median $\rho_{\mathrm{wait}}$ stays in $0.0016\text{--}0.0027$ ($d=2\text{--}128$) and $\rho_{\mathrm{write}}$ in $0.078\text{--}0.13$ ($d=1\text{--}128$; worst-case maxima $0.012$ and $0.23$; Figure~\ref{fig:ext-depth}). In CE-only runs, frontier writes remain readable through $d=2$ ($0.62\text{--}0.86$; $99.3\%\text{--}100\%$ accuracy), but $\rho_{\mathrm{wait}}$ reaches $0.92\text{--}0.97$ at $d=2$ and $0.98\text{--}1.03$ at $d=3$, pushing depth-3 entity writes past tolerance on every chain (median $\rho_{\mathrm{write}}\in[1.49,1.71]$; $0\%$ of chains correct from loop 3 onward). Even from one clean loop, CE-only shifts unexecuted waiting relations to $0.91\text{--}0.97$ ($94\%\text{--}99\%$ misread after four clean-context loops) versus $0.001\text{--}0.002$ under Wait-CS, explaining why waiting reset is required in Tables~\ref{tab:ext-reuse}--\ref{tab:ext-realign}.

\paragraph{Depth-128 accuracy rises sharply as both error ratios first fall below $1$ in Clean Wait-CS.} Along 10k-interval trajectories (Figure~\ref{fig:ext-training}), read tolerance stays pinned near $\tau_{50}\in[0.73,1.11]$, while CE-only remains above tolerance from 20k onward ($\max_t\rho_{\mathrm{write}}\in[1.39,1.68]$, $\max_t\rho_{\mathrm{wait}}\in[0.99,1.20]$; $\le 0.7\%$ accuracy). In the Clean Wait-CS run, depth-128 accuracy rises from $12\%$ at 60k updates to $61\%$ at 70k, when both error ratios first fall below $1$ ($0.15$ for waiting drift and $0.90$ for write error). At 80k, the write ratio briefly rises to $1.11$ and accuracy falls to $45\%$. From 140k to 200k, accuracy stays at $100\%$, with $\max_t\rho_{\mathrm{wait}}$ between $0.002$ and $0.02$ and $\max_t\rho_{\mathrm{write}}$ between $0.13$ and $0.52$. Across the paired training trajectories, every checkpoint with at least $99\%$ depth-128 accuracy has both ratios at or below $1$ at every measured depth.

\paragraph{Denoising Wait-CS induces active multi-loop contraction.} Dense Denoising Wait-CS runs follow the same two-stage order (Figure~\ref{fig:read-tolerance-gate}): one-loop clean waiting error falls first ($0.81$ at 20k $\to 0.21$ at 30k $\to 0.002$ at 200k), followed by entity write error ($0.84\text{--}0.86$ through 50k $\to 0.31$ at 150k $\to 0.10$ at 200k; $93\%$ accuracy at 130k and $100\%$ from 140k). Across the four Denoising Wait-CS checkpoints tested, a rotated waiting relation returned to its unperturbed distance ratio within four loops when the rotation along its one-loop error direction was below a threshold between $\lambda=0.5$ and $\lambda=1$. For seed 7 at 200k updates, the four-loop distance ratio was $0.006$ at $\lambda=0.8$ and $1.04$ at $\lambda=1$. Unperturbed CE-only waiting tokens drift outward ($0.91$, $0.96$, and $1.05$ after $1$, $4$, and $16$ loops). Clean Wait-CS's Gaussian perturbation recovery is reported in Table~\ref{tab:controlled-attraction}, whereas the rotation probe here evaluates Denoising Wait-CS and CE-only.
\endgroup

\end{document}